\documentclass[10pt,journal,letterpaper,twoside]{IEEEtran}

\usepackage{newtxtext}
\usepackage{amsmath,amssymb,mathtools}
\usepackage{amsthm}
\usepackage{newtxmath}
\usepackage{booktabs, multirow, array, tabularx}
\newcolumntype{L}[1]{>{\raggedright\arraybackslash}p{#1}}
\usepackage[table]{xcolor}
\usepackage{colortbl}
\usepackage{algorithm}
\usepackage[noend]{algpseudocode}
\usepackage{enumitem}
\usepackage{xspace}
\usepackage{microtype}
\usepackage{graphicx}
\makeatletter
\long\def\@makecaption#1#2{%
  \vskip2pt
  {\normalfont\fontsize{8.5}{10.2}\selectfont\noindent\textbf{#1.}\ #2\par}
  \vskip2pt}
\makeatother
\usepackage{pifont}
\usepackage{listings}
\usepackage{url}
\usepackage{cite}
\usepackage{placeins}
\usepackage[most]{tcolorbox}
\usepackage[hidelinks]{hyperref}

\graphicspath{{./}{fig/}{logos/}}
\makeatletter
\def\input@path{{./}}
\makeatother

\definecolor{Ink}{HTML}{20262E}
\definecolor{Navy}{HTML}{274C77}
\definecolor{Teal}{HTML}{2A8178}
\definecolor{Orange}{HTML}{C66B2B}
\definecolor{Brick}{HTML}{A64B3C}
\definecolor{Line}{HTML}{C8D2D9}
\definecolor{PaleBlue}{HTML}{F0F5F8}
\definecolor{PaleTeal}{HTML}{F1F8F5}
\definecolor{PaleGray}{HTML}{F5F6F7}
\definecolor{PaleOrange}{HTML}{FFF5ED}
\definecolor{SkillZipPaleGrey}{HTML}{ECEEF0}
\definecolor{LossyGrey}{HTML}{7A848C}
\definecolor{DupYellow}{HTML}{FCEFC4}   
\definecolor{KeepGreen}{HTML}{D4E8DC}   
\definecolor{GuardBlue}{HTML}{D6E6F5}   
\definecolor{PreprintBlue}{HTML}{28658A}
\definecolor{PreprintBlueDark}{HTML}{1F4F6C}
\definecolor{PreprintGreen}{HTML}{2C805B}
\definecolor{PreprintGreenDark}{HTML}{226548}
\definecolor{PreprintOrange}{HTML}{C5672D}
\definecolor{PreprintRule}{HTML}{626A70}
\definecolor{SkillZipBlue}{RGB}{35,79,119}
\definecolor{SkillZipGreen}{RGB}{45,105,78}
\definecolor{SkillZipPaleBlue}{RGB}{232,240,247}
\definecolor{SkillZipPaleGray}{RGB}{245,246,247}
\definecolor{ResultRed}{HTML}{B43D36}

\newtcolorbox{abstractbox}{
  enhanced,
  breakable,
  colback=PaleBlue,
  colframe=PreprintBlue,
  boxrule=0.55pt,
  arc=2pt,
  left=5pt,
  right=5pt,
  top=4pt,
  bottom=4pt,
  before skip=0pt,
  after skip=5pt,
  fontupper=\small
}

\newtcolorbox{projectbox}{
  enhanced,
  breakable,
  colback=PaleTeal,
  colframe=PreprintGreen,
  boxrule=0.55pt,
  arc=2pt,
  left=5pt,
  right=5pt,
  top=3pt,
  bottom=3pt,
  before skip=0pt,
  after skip=7pt,
  fontupper=\small
}

\newtcolorbox{glancebox}{
  enhanced,
  breakable,
  title={SkillZip Pro Max at a glance},
  colback=PaleOrange,
  colframe=PreprintOrange,
  colbacktitle=PreprintOrange,
  coltitle=white,
  fonttitle=\bfseries\rmfamily\footnotesize,
  fontupper=\small,
  boxrule=0.55pt,
  arc=2pt,
  left=5pt,
  right=5pt,
  top=3pt,
  bottom=3pt,
  toptitle=2pt,
  bottomtitle=2pt,
  before skip=5pt,
  after skip=7pt
}

\newtcolorbox{takeawaybox}[1][]{
  enhanced,
  title={Result},
  colback=PaleTeal,
  colframe=PreprintGreen,
  colbacktitle=PaleTeal,
  coltitle=PreprintGreenDark,
  fonttitle=\bfseries\rmfamily\footnotesize,
  fontupper=\small,
  boxrule=0.55pt,
  arc=2pt,
  left=5pt,
  right=5pt,
  top=3pt,
  bottom=3pt,
  toptitle=2pt,
  bottomtitle=2pt,
  before skip=5pt,
  after skip=6pt,
  #1
}

\newtcolorbox{insightbox}[2]{
  enhanced,
  colback=PaleOrange,
  frame hidden,
  borderline west={2.6pt}{0pt}{PreprintOrange},
  sharp corners,
  boxrule=0pt,
  fontupper=\small,
  coltitle=PreprintOrange,
  fonttitle=\bfseries\rmfamily\footnotesize,
  detach title,
  before upper={\tcbtitle\ \ },
  title={\textsc{Observation #1}\ \ #2.},
  left=9pt,
  right=6pt,
  top=3pt,
  bottom=3pt,
  before skip=6pt,
  after skip=6pt
}

\newtcolorbox{roadmapbox}{
  enhanced,
  breakable,
  title={Appendix roadmap},
  colback=PaleBlue,
  colframe=PreprintBlue,
  colbacktitle=PreprintBlue,
  coltitle=white,
  fonttitle=\bfseries\rmfamily\small,
  fontupper=\small,
  boxrule=0.55pt,
  arc=2pt,
  left=6pt,
  right=6pt,
  top=4pt,
  bottom=4pt,
  toptitle=2pt,
  bottomtitle=2pt,
  before skip=4pt,
  after skip=8pt
}

\newtcolorbox{promptbox}[1][]{
  enhanced,
  breakable,
  title={#1},
  colback=PaleBlue,
  colframe=PreprintBlue,
  colbacktitle=PreprintBlue,
  coltitle=white,
  fonttitle=\bfseries\rmfamily\footnotesize,
  fontupper=\ttfamily\footnotesize\raggedright,
  boxrule=0.5pt,
  arc=2pt,
  left=6pt,
  right=6pt,
  top=4pt,
  bottom=4pt,
  toptitle=2pt,
  bottomtitle=2pt,
  before skip=5pt,
  after skip=6pt,
  before upper={\setlength{\parskip}{2pt}}
}

\newcommand{\method}{\textsc{SkillZip~Pro~Max}\xspace}
\newcommand{\base}{\textsc{SkillZip}\xspace}

\newcommand{\cmark}{\ding{51}}
\newcommand{\xmark}{\ding{55}}
\newcommand{\Description}[1]{}

\newcommand{\resultnum}[1]{\textcolor{ResultRed}{\textbf{#1}}}

\theoremstyle{definition}
\newtheorem{definition}{Definition}[section]

\theoremstyle{plain}
\newtheorem{proposition}[definition]{Proposition}
\newtheorem{corollary}[definition]{Corollary}

\lstdefinestyle{compactjson}{
  basicstyle=\ttfamily\scriptsize,
  columns=fullflexible,
  breaklines=true,
  frame=single,
  rulecolor=\color{Line},
  backgroundcolor=\color{PaleGray},
  xleftmargin=2pt,
  xrightmargin=2pt,
  aboveskip=5pt,
  belowskip=5pt,
  showstringspaces=false
}

\setlist[itemize]{leftmargin=*,topsep=2pt,itemsep=1pt,parsep=0pt,partopsep=0pt}
\setlist[enumerate]{leftmargin=*,topsep=2pt,itemsep=1pt,parsep=0pt,partopsep=0pt}
\microtypesetup{expansion=true,protrusion=true}
\makeatletter
\renewcommand{\section}{\@startsection{section}{1}{\z@}{12pt plus 2pt minus 2pt}{3pt plus 1pt minus .5pt}{\normalfont\normalsize\centering\scshape}}
\renewcommand{\subsection}{\@startsection{subsection}{2}{\z@}{10pt plus 2pt minus 1pt}{3pt plus 1pt minus .5pt}{\normalfont\normalsize\itshape}}
\makeatother
\AtBeginDocument{%
\setlength{\abovedisplayskip}{6pt plus 1pt minus 1pt}%
\setlength{\belowdisplayskip}{6pt plus 1pt minus 1pt}%
\setlength{\abovedisplayshortskip}{0pt plus 1pt}%
\setlength{\belowdisplayshortskip}{4pt plus 1pt minus 1pt}%
}

\newcommand{\AvgGain}{23.0}\newcommand{\MinGain}{4.7}\newcommand{\MaxGain}{44.8}

\newcommand{\LiveMathN}{82}\newcommand{\LiveBfclN}{36}\newcommand{\LiveSsN}{36}\newcommand{\LiveMathTokSR}{16.0}\newcommand{\LiveMathFlatPenaltyAbs}{32.1}\newcommand{\LiveBfclFlatPenaltyAbs}{82.9}

\newcommand{\ProSaveEvolved}{3.4}\newcommand{\MaxSaveEvolved}{9.2}
\newcommand{\ProHitEvolved}{0.772}\newcommand{\MaxHitEvolved}{0.801}
\newcommand{\ProColdPlat}{553}\newcommand{\MaxColdPlat}{513}
\newcommand{\ProHitPlat}{0.966}\newcommand{\MaxHitPlat}{0.978}
\newcommand{\ProWarmPlat}{34.6}\newcommand{\MaxWarmPlat}{32.4}
\newcommand{\SupportSrcCold}{2037}\newcommand{\SupportProCold}{2040}\newcommand{\SupportMaxCold}{1005}
\newcommand{\SupportProHitV}{0.577}\newcommand{\SupportMaxHitV}{0.810}
\newcommand{\SupportProWarmV}{244.3}\newcommand{\SupportMaxWarmV}{137.5}
\newcommand{\SupportProWarmVBig}{316.3}\newcommand{\SupportMaxWarmVBig}{153.1}

\newcommand{\AffiliationLogoStrip}{%
  \parbox{\textwidth}{%
    \normalfont\normalsize
    \raggedright
    \raisebox{0.010in}[0.33in][0pt]{%
      \includegraphics[height=0.255in,keepaspectratio]{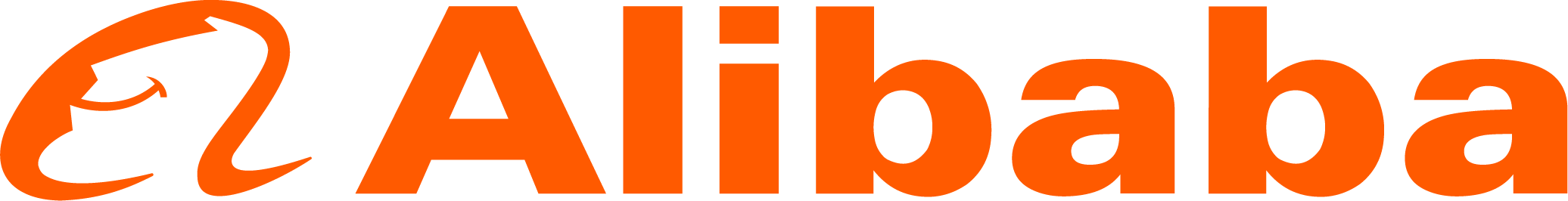}}%
    \hspace{0.30in}%
    \raisebox{-0.055in}[0.5in][0pt]{%
      \includegraphics[height=0.4in,keepaspectratio]{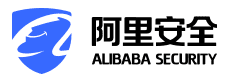}}%
    \hspace{0.30in}%
    \raisebox{-0.045in}[0.5in][0pt]{%
      \IfFileExists{logos/hust.png}{%
        \includegraphics[height=0.42in,keepaspectratio]{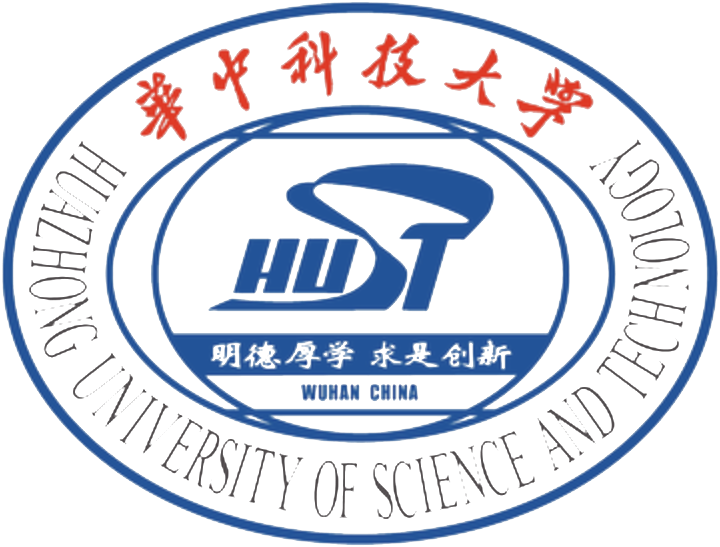}}{%
        \raisebox{0.02in}{\parbox[b]{1.05in}{\centering\footnotesize\bfseries
          HUST\\[0.5pt]\mdseries\scriptsize Huazhong Univ. of\\Sci.\ \& Tech.}}}}%
    \hspace{0.30in}%
    \raisebox{0.010in}[0.33in][0pt]{%
      \includegraphics[height=0.315in,keepaspectratio]{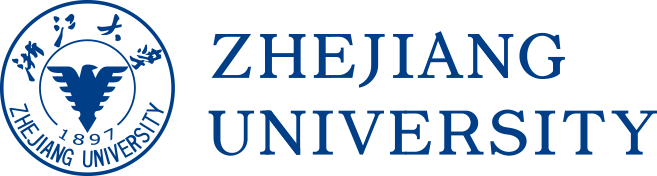}}%
    \par\vspace{0.05in}%
    \noindent\color{PreprintRule}\rule{\textwidth}{0.55pt}%
    \par\vspace{0.235in}%
  }%
}

\newcommand{\pro}{\textsc{SkillZip~Pro}\xspace}
\hypersetup{pdftitle={SkillZip Pro Max: Bridging the Last Gap from Skill Compression to Real Cost Savings for Self-Evolving Agents},pdfauthor={Xiaofan Bai, Shixin Li, Chao Liu, Hongqiang Lin, Di Wu, Mingli Song, Xuan Jin, Xiaojing Ma, Xipeng Cao, Yuhong Li},pdfsubject={Cache-aware compression of progressively loaded agent skills},pdfkeywords={agent skills, skill compression, prefix caching, KV cache, self-evolving agents, serving cost}}
\title{\AffiliationLogoStrip\par{\normalfont\fontsize{19.0}{22.5}\selectfont
SkillZip Pro Max: Bridging the Last Gap from Skill Compression 
\\to Real Billing Cost Savings for Self-Evolving Agents
}}
\author{{\normalsize Xiaofan Bai$^1$, Shixin Li$^{1,2}$, Chao Liu$^1$, Hongqiang Lin$^{1,3}$, Di Wu$^1$, Mingli Song$^3$,\\[-0.12em]
Xuan Jin$^{1,\dagger}$, Xiaojing Ma$^2$, Xipeng Cao$^1$, Yuhong Li$^1$}\\[-0.12em]
{\footnotesize $^1$Alibaba Group\quad $^2$Huazhong University of Science and Technology \quad $^3$Zhejiang University}\\[-0.12em]
{\scriptsize\ttfamily baixiaofan.bxf@alibaba-inc.com}\\[-0.12em]
{\footnotesize $^\dagger$Project leader}}
\IEEEtitleabstractindextext{%
\begin{abstractbox}
\textbf{Abstract---}
Self-evolving agents accumulate lessons and exceptions in reusable skills. SkillZip compresses repeated instructions within a skill, and SkillZip Pro extends this approach to progressively loaded file bundles while preserving loading paths and public entries. However, fewer tokens do not always mean less real billing cost. To turn these token reductions into serving-cost savings, a compiler must also preserve input that the inference cache can reuse. We introduce \method, which extends SkillZip Pro by accounting for cache reuse when choosing how to compress and organize skill files. For each option that preserves the skill’s requirements, it tokenizes complete requests and calculates the total cost of building the files and processing their inputs, charging cached and uncached tokens separately. Instructions shared by private branches are moved to a common prefix, allowing requests that use different branches to reuse cached computation. For continual compression, as skills evolve, updates are applied immediately to the skills. The system recompresses these files only when the expected savings on future requests outweigh the cost of recompression and the extra cost of processing previously cached tokens again.

In our comprehensive experimental evaluation, SkillZip Pro Max consistently costs less than existing skill compression methods in all settings with shared prefixes and discounted hits. When cached input costs one tenth of new input, it saves 23\% on average over token-only compression. On a six-route triage library, it reduces warm cost by 44\% and tariff-priced input cost by 17\% relative to SkillZip Pro. External-cache evaluations reduce weighted cost by 45--60\% relative to SkillZip Pro, and the compressed skills achieve comparable task performance on three benchmarks with 6--24\% fewer input tokens during real API experiments. On a production content audit skill's reconstructed update windows, cost is 24\% lower than SkillZip Pro rebuilds with comparable and even slightly better performance than the uncompressed one. 
\end{abstractbox}
\begin{projectbox}
\textbf{Available at:}
\url{https://github.com/yutou520131/SkillZip-Pro-Max}
\end{projectbox}}
\begin{document}
\bstctlcite{IEEEexample:BSTcontrol}
\maketitle\thispagestyle{empty}\IEEEdisplaynontitleabstractindextext
\section{Introduction}
A reusable agent skill usually contains a root file that selects a procedure, reference files that provide details when needed, and public subskills that support direct calls. As the agent evolves, it adds lessons and exceptions to this library, often repeating existing instructions. \pro removes this repetition across files while preserving loading paths and public entries~\cite{skillzippro}. This paper asks the next question: \emph{which faithful representation costs least to serve?}

\begin{figure}[t!]
\centering\includegraphics[width=\columnwidth]{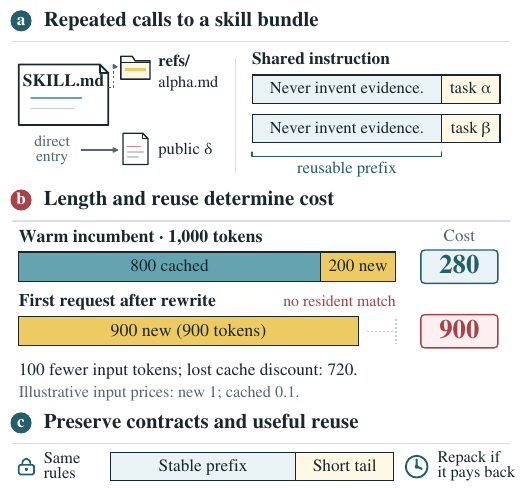}
\caption{\textbf{Request length and cache reuse determine serving cost together.} Progressive loading selects the content in a request, while prefix caching determines which tokens can reuse prior computation. The illustrative warm request costs 280 units; a shorter rewrite with no matching prefix costs 900 units. Cached and new tokens cost 0.1 and 1 unit, respectively.}
\label{fig:motivation}
\end{figure}

Serving cost depends on both request length and cache reuse. Inference engines retain key--value (KV) states for matching request prefixes~\cite{vllmprefix,zheng2024sglang}. Reusing these states saves prefill computation and can reduce input charges when cached tokens have a lower price. Figure~\ref{fig:motivation} illustrates why preserving a prefix matters. At prices of 0.1 per cached token and 1 per new token, a request with 800 cached and 200 new tokens costs $800\times0.1+200=280$ units. A shorter, 900-token request costs 900 units if its first line changes and the prefix no longer matches. Reducing serving cost therefore requires considering both the tokens removed and the cache reuse retained. Removing uncached branch text saves its full input price on each request.

SkillZip Pro's main study reports 19.7\% fewer deployed tokens and 14.3\% fewer loaded-path tokens on 102 paired tasks, with task success comparable to the uncompressed source (Section~\ref{sec:inherited}). These measurements quantify the text stored and loaded; serving cost also depends on which tokens reuse cached computation.

\method extends SkillZip Pro from token reduction to serving-cost selection through three components. A \emph{request ledger} tokenizes complete assembled requests and records their cache hits through replay. A \emph{content-and-layout selector} compares valid representations by the resulting cost, with a rendering step that places universally shared instructions in a common prefix. A \emph{selective repack gate} manages updates: it applies each source patch immediately and performs additional recompression when the forecast saving covers rebuilding and cache migration.

Candidate selection is evaluation-free: replay determines each candidate's cost from tokenized requests, the cache policy, and initial cache residency. Traces or scenarios supply traffic and worker assignments, so the same inputs reproduce the selection. Separate API runs measure task behavior and input-token savings.

Cache-aware prompt compression and context ordering already account for the value of prefix reuse~\cite{capc,cacheweaver,contextpipe}. Skill bundles introduce additional structural requirements: removed instructions need surviving evidence, public entries need standalone support, and loading guards must remain intact. SkillZip Pro Max optimizes serving cost while satisfying these requirements. Our contributions are:
\begin{itemize}
\item \textbf{An explicit serving-cost objective.} We combine new-token cost, cached-token cost, and rebuild cost. Section~\ref{sec:analysis} derives a cost identity for comparing representations.
\item \textbf{A cache-aware extension of SkillZip Pro.} SkillZip Pro Max selects content, legal layout, and repack actions from a validated pool. Section~\ref{sec:method} includes SkillZip Pro's representation in the pool and compares all candidates on the same declared workload.
\item \textbf{Lower serving cost across cache settings.} SkillZip Pro Max has lower cost than every compared policy in the 72 cache settings with shared prefixes and discounted hits. At a cache-to-new input price ratio of $\rho=0.1$, it saves 23.0\% on average over token-only compression. The triage evaluation gives 44\% lower warm cost and 17\% lower tariff-priced input cost relative to SkillZip Pro. External-cache evaluations give 45--60\% lower weighted cost relative to SkillZip Pro.
\item \textbf{Lower input tokens with nearly no task performance loss.} In API evaluations on three benchmarks, the shared cold-request artifact used by SkillZip Pro and SkillZip Pro Max reduces provider-reported input by 6.2--23.5\%. Its task success matches or exceeds the source. Direct-entry checks exercise public subskills independently; two further models test token savings (Section~\ref{sec:live}).
\item \textbf{Continual compression mode for growth control.} Across a 12-generation update stream, selective SkillZip Pro Max reduces mean deployed size by about 48\% against the source and lifecycle cost by about 29\% against SkillZip Pro. Section~\ref{sec:evoloop} connects these savings with SkillZip's three-model finding that early Zip-on-Write limits growth while retaining task performance.
\end{itemize}

\section{Related Work}
\label{sec:related}
\subsection{Self-Evolving Agents and Reusable Skills}
Self-evolving agents store procedures that they can reuse in later tasks. Voyager builds an executable skill library, while Reflexion uses verbal feedback to guide later attempts~\cite{wang2023voyager,shinn2023reflexion}. Agentic Context Engineering maintains playbooks through generation, reflection, and curation~\cite{zhang2025ace}. As experience adds knowledge to these libraries, repeated checks can accumulate alongside new exceptions. SkillZip Pro Max reorganizes those instructions while preserving their source contract.

When an evolution patch adds, corrects, or restates a rule, SkillZip Pro Max refreshes the affected contract and selects a valid serving representation. Upstream learning algorithms therefore interact with the compiler through the source files.

\subsection{Prompt and Context Compression}
LLMLingua and LongLLMLingua reduce prompt text at several granularities~\cite{jiang2023llmlingua,jiang-etal-2024-longllmlingua}. LLMLingua-2 learns token-retention decisions, and Selective Context filters text by information content~\cite{pan2024llmlingua2,li2023selective}. Gisting uses learned summary tokens, while RECOMP compresses retrieved documents before generation~\cite{mu2023gisting,xu2024recomp}. These approaches reduce the context consumed by a model.

Compressing reusable skills requires preserving procedures as well as text. SkillZip Pro Max retains rare prohibitions, file targets, and loading conditions, together with the standalone support needed by public subskills. Learned compressors can supply additional candidates that satisfy the \mbox{same structural contracts.}

\subsection{Skill Compression, Compilation, and Representation}
SkillReducer optimizes skill text for token efficiency using checks and corrective feedback~\cite{gao2026skillreducer}; we evaluate a per-file adaptation on directory bundles. SkillZip Pro preserves obligations and loading relationships across files, and SkillZip Pro Max selects among its valid outputs according to cache-aware serving cost.

Skill-to-LoRA converts skill-guided demonstrations into model adapters~\cite{zhang2026skilltolora}. Formal Skill represents procedures through schemas, hooks, and state~\cite{zhang2026formalskill}. SkVM compiles skills using model and harness capability profiles~\cite{chen2026skillrt}. SkillZip Pro Max retains ordinary Markdown files, allowing the compressed bundle to use the existing file loader.

SkillZip factors shared rules and procedures while retaining typed coverage~\cite{bai2026skillzipevaluationfreeskillcompression}. SkillZip Pro extends this principle to resource graphs, progressive loading, public entries, and updates~\cite{skillzippro}. SkillZip Pro Max adds cache-conditioned selection and repack timing. Comparisons with SkillZip Pro isolate this additional layer; comparisons with the source measure the total compression benefit.

\subsection{Prefix Caching and Attention Reuse}
PagedAttention manages KV memory for inference serving~\cite{kwon2023paged}. vLLM's prefix-cache keys include the preceding token blocks~\cite{vllmprefix}. SGLang uses radix-tree prefix reuse~\cite{zheng2024sglang,sglangradix}. Both policies reuse a state when the leading tokens and their preceding context match. Prompt Cache and CacheBlend support other forms of attention reuse with different compatibility rules~\cite{promptcache,yao2025cacheblend}.

SkillZip Pro Max takes cache policies as deployment inputs through a profile that specifies tokenization, keys, initial residency, and event order. Replay uses this profile to compute each representation's reuse and cost. The same interface supports recorded traffic and \mbox{reproducible request schedules.}

\subsection{Cache-Aware Compression and Context Assembly}
CAPC uses a two-tier cost model for cache-aware prompt compression~\cite{capc}. CacheWeaver orders a fixed evidence set to extend shared prefixes~\cite{cacheweaver}. ContextPipe optimizes context assembly, and PANDO connects online skill distillation with cache-aware prompting~\cite{contextpipe,pando}. These methods optimize compressed content or its placement for reuse.

In a skill graph, scope and loading rules constrain where instructions can be placed. SkillZip Pro Max also requires surviving evidence for each removal and standalone support for public entries. Our controls separate cache-aware scoring, legal reordering, and content compression. A context-assembly system can use the same ledger by supplying its own serializer and placement interface.

\subsection{Structural Compression and Positioning}
Minimum description length balances a shared explanation against its residual exceptions~\cite{grunwald2007mdl,galbrun2022mdl}. Sequitur and Re-Pair exploit repeated sequences~\cite{nevill1997sequitur,larsson2000repair}. SkillZip applies shared structure to typed instructions, and SkillZip Pro extends that sharing to account for execution scope. SkillZip Pro Max further accounts for the serving value of reuse: the same text has different costs when cached, evicted, or placed after changing user content.

The related methods fall into five groups.
\begin{itemize}
\item \textbf{Prompt compression} (LLMLingua family, RECOMP, gisting) shortens prompts or learns compressed states; its outputs can serve as additional content candidates.
\item \textbf{SkillReducer} optimizes the text of individual skill files with checks and feedback; it is our skill-specific baseline.
\item \textbf{SkillZip and SkillZip Pro} compress typed structure over a progressively loaded resource graph with coverage witnesses, routing, and public entries; they are our structural kernel and direct predecessor.
\item \textbf{CAPC and CacheWeaver} price compression with cache tiers or reorder fixed evidence; they correspond to our CAPC-style scorer and Order-only control.
\item \textbf{ContextPipe and SkVM} integrate context assembly or skill execution into the runtime and harness; they are complementary systems.
\end{itemize}
SkillZip Pro Max combines these ideas by searching over validated content, layout, and repack actions. Source contracts determine which candidates are valid, and cache scenarios determine their costs. These inputs make selection reproducible without task-quality labels.

\section{Problem Formulation}
\label{sec:formulation}
\subsection{A Skill Is a Resource Graph}
We represent a skill bundle as a directed graph $B=(V,E,r)$, where files are nodes in $V$ and $r$ is the main entry. Each edge in $E$ records an explicit reference to a file or subskill and its loading condition, called a \emph{guard}. Nodes retain their canonical paths, media types, digests, loading classes, and entry classes. Code, schemas, data tables, and binary assets remain byte-identical unless a dedicated transformation is configured.

Discovery preserves the source's loading rules: unresolved links are reported with their source sentences intact, and unknown guards remain explicit. Traversal uses a visited set while retaining cyclic edges; external resources remain opaque. The resulting graph identifies where an instruction is reachable and where a surviving copy can support removal of a repetition.

Let $S_v$ be the authored source at version $v$ and $B_v$ its compiled representation, whose fidelity is checked against $S_v$. During evolution, each patch updates the source first; a source-to-artifact map then applies the change to the compiled bundle or triggers reconstruction.

\subsection{Four Cost Layers Under Progressive Loading}
SkillZip Pro reports tokens at four layers: the \emph{catalog} contains selection metadata; \emph{activation} exposes the chosen entry document; a \emph{loaded path} contains that entry and the files a task reads; and \emph{deployment} counts the complete package. Together, these layers show how compression changes storage and the text exposed on \mbox{each execution path.}

For task path $z$, let $V_z$ be the sequence of resources exposed by the loader, with repeated reads counted again. Then $T_{\rm path}(B,z)$ counts the exposed text, including activation, while $T_{\rm dep}(B)$ counts each packaged text file once. Catalog, activation, and lazy-read counts can also be reported separately.

SkillZip Pro optimizes weighted token exposure, and SkillZip Pro Max extends the calculation to the cost of complete requests. The serializer includes role delimiters, host context, user text, history, tool calls, and file responses in their actual order. The four layers describe exposure, while complete requests determine the input charge.

\subsection{Entry Independence and Loading Scope}
A \emph{private} entry is called through its declared host. A \emph{public} entry supports direct calls through its declared path, with the instructions and dependencies needed to run without loading the root. A \emph{conditional} entry relies on a host context guaranteed by the deployment. Let $\mathcal{R}(B,e)$ denote the context legally reachable from entry $e$. Sharing an instruction with a host is valid only when that host is guaranteed in this context; public entries retain their own required support.

Let $A_e$ be the obligations extracted for entry $e$. Its independence score is the fraction of obligations covered in $\mathcal{R}(B,e)$ multiplied by an indicator of discoverability---whether the loader can find the declared entry. We report the mean and lowest entry scores, and require every public entry to remain fully covered and discoverable. Conditional entries are checked both with and without \mbox{their host.}

\subsection{Typed Contracts and Admissible Compression}
Each resource carries a typed contract
\begin{equation}
 \mathcal C=(I,W,T,R,O,E,P,L).
\end{equation}
The fields describe applicability and interfaces $I$, workflow edges $W$, tools $T$, obligations and prohibitions $R$, outputs $O$, evidence $E$, provenance $P$, and locked material $L$. Each atomic record retains its source span, guard, scope, polarity, and protected literals. The admissible set $\mathcal A(S_v)$ contains representations whose materialized files pass contract and loading checks against the current source.

Three protection classes govern edits. \textbf{C0} preserves output interfaces as contiguous verbatim blocks, and \textbf{C1} locks exemptions, prohibitions, and high-risk boundaries. \textbf{C2} requires evidence, called a \emph{witness}, for each compressed obligation. W1 identifies a surviving literal copy; W2 performs deterministic checks of protected terms and polarity; and optional W3 applies a frozen entailment checker to the surviving evidence. Unique rules remain explicit even when rarely used.

\subsection{Deployment Profiles and Complete Requests}
\label{sec:profile}
A deployment profile $\theta$ specifies tokenization, serialization, loader behavior, and cache policy. It also records model identity, cache capacity, eviction, worker assignment, and prices. A scenario $\omega$ supplies the initial cache state and an ordered stream of requests, file reads, continuations, patches, and cache events. Serializing and tokenizing request $t$ gives
\begin{equation}
 x_t(B;\theta,\omega)=\operatorname{Tok}_{\theta}
       (\operatorname{Serialize}_{\theta}(B,\omega,t)).
\end{equation}
The cache adapter is a transition function
\begin{equation}
 (H_t,s_{t+1})=\Phi_{\theta}(x_t,s_t,e_t),\quad
 N_t=|x_t|,\quad U_t=N_t-H_t.
 \label{eq:transition}
\end{equation}
Here $s_t$ is the cache state and $e_t$ contains the relevant insertion, invalidation, and scheduling events. Of the $N_t$ input tokens, $H_t$ are reused and $U_t$ are newly processed. Cache keys can depend on the preceding prefix, adapters, multimodal inputs, and salts~\cite{vllmprefix,sglangradix}. Tokenizing each complete request ensures that joins and delimiters are counted.

For a resident full-block prefix cache with block size $b$, a matching prefix of length $\ell$ yields $b\lfloor\ell/b\rfloor$ reusable tokens, subject to lookup caps and residency. Other engines and cache designs plug in their own transition function $\Phi_\theta$.

\subsection{The Joint Cost Objective}
Under a linear input tariff, the lifecycle objective over a declared horizon of $M$ requests is
\begin{equation}
 J(B;\omega,\theta)=K(B)+\sum_{t=1}^{M}
           \left(p_u U_t+p_h H_t\right).
 \label{eq:objective}
\end{equation}
An uncached token costs $p_u$ and a cached token costs $p_h$. $K(B)$ is the additional build cost of producing $B$ at the current decision, expressed in the same units; past compilation costs are not charged again. Lifecycle totals accumulate these charges from the initial build through subsequent updates. With $p_u=1$, the ratio $\rho=p_h/p_u$ specifies the cached price: for example, $\rho=0.1$ prices a cached token at one tenth of a new token. Build time, storage size, and input cost retain their natural units, with an explicit conversion for combined lifecycle accounting. The deployment profile specifies any additional tariff rules.

For self-hosted engines, the profiled function $g_\theta$ maps token workload to GPU time or latency, with inputs $(U,H,N,O,q)$ that include output length $O$ and load $q$. Calibration incorporates batching, kernels, and memory traffic. The linear tariff provides a simple input-cost objective; Section~\ref{sec:setup} specifies the counters and prices used in our evaluations.

Given scenario weights $w_\omega$, SkillZip Pro Max selects
\begin{equation}
 B^*=\arg\min_{B\in\mathcal A_C(S_v)}
       \sum_{\omega\in\Omega}w_\omega J(B;\omega,\theta).
 \label{eq:select}
\end{equation}
The weights $w_\omega$ are nonnegative and sum to one. The finite validated pool $\mathcal A_C$ includes the current source and a valid incumbent, such as SkillZip Pro's bundle. Selection compares content, legal layouts, and repack actions within this pool. When traffic is uncertain, a worst-case objective can replace the weighted average.

\subsection{Evaluation-Free Selection}
Source contracts and request scenarios provide all selection inputs. The compiler records the costs of model-assisted extraction and optional W3 checks, then uses token-level replay to determine each candidate's cache reuse. Final selection therefore requires no task-quality evaluation.

Requests and cache events come from recorded traces or declared scenarios, with fixed continuations holding the replay workload constant. Separate rollouts test task behavior.

\section{Analysis: When Does Compression Lower Serving Cost?}
\label{sec:analysis}
Structural validity determines which representations may be compared, and serving cost determines which of them to deploy. We first explain the scope constraints, then derive the cache-aware ranking rule.

\subsection{Scoped Sharing Comes Before Cache Optimization}
Suppose a $q$-token rule appears in $k$ branches. One shared copy and $k$ references of length $d$ save $(k-1)q-kd$ deployment tokens. Choosing the sharing scope also determines runtime exposure. Moving a rule used with probability $p$ into the always-loaded root adds about $(1-p)q$ expected tokens, excluding dispatch overhead. SkillZip Pro therefore shares the rule at the lowest legal scope covering its uses.

Cache reuse must respect the same scope requirement: a guarded rule keeps its condition, and independent public entries retain standalone support. A useful special case occurs when every private branch requires the same unguarded line and every request loads one branch, so $p=1$. Moving one copy into the common root then preserves instruction exposure while extending the shared prefix. SkillZip Pro Max's rendering step uses this case (Section~\ref{sec:render}).

\subsection{Guarded Capsules and Host Entailment}
A conditional body of length $q$ can move to an on-demand file behind a $d$-token dispatcher that retains the guard, file target, and loading instruction. At activation probability $p$, the idealized exposure saving is $(1-p)q-d$. SkillZip Pro Max evaluates complete requests, including tool wrappers, repeated reads, and placement, and retains the capsule when it reduces net serving cost.

Host entailment permits removal of a repetition when the entry is guaranteed to load the supporting host text. The witness binds the host digest, loader configuration, and scope, so a host change invalidates that support. Without a host guarantee, the entry receives self-contained support or the \mbox{current source.}

\subsection{Witnessed Deletion Preserves the Contract}
Each removed obligation $a$ has a witness that survives the full edit set and remains reachable wherever $a$ applies. C0 and C1 continue to require verbatim preservation, and ambiguous extractions retain the original source span.

\begin{proposition}[Conditional structural preservation]
Assume the extracted contract contains every obligation of interest and each accepted witness relation is sound for its declared scope. If materialization preserves locked bytes, all required atoms have valid surviving witnesses, and each entry keeps its required routing, workflow order, and coverage, then the materialized bundle preserves that extracted contract at every checked entry.
\end{proposition}
\begin{proof}
Consider any required atom and an entry where it applies. The atom is either retained in that entry's reachable context or has a sound witness there. Routing checks ensure that the witness remains reachable, and public-entry checks verify standalone support. Locked atoms are preserved directly. Workflow edges retain their precedence. Applying the argument to every atom and entry gives full contract coverage.
\end{proof}
Under the stated assumptions, surviving witnesses provide contract coverage, which is checked again after the files are materialized. Section~\ref{sec:live} tests the bundles' behavior.

\subsection{The Value of Tokens and Cache Reuse}
\begin{proposition}[Exact ranking under a linear input tariff]
For two admissible candidates $a$ and $b$ evaluated from the same initial state on the same scenario, define $\Delta N=\sum_t(N_t^a-N_t^b)$ and $\Delta H=\sum_t(H_t^a-H_t^b)$. Candidate $b$ is cheaper precisely when
\begin{equation}
 p_u\Delta N>(p_u-p_h)\Delta H+K(b)-K(a).
 \label{eq:criterion}
\end{equation}
\end{proposition}
\begin{proof}
Substitute $U=N-H$ in Equation~\eqref{eq:objective}, subtract the two objectives, and rearrange. Each candidate's hit count comes from its own complete replay, so all downstream changes in residency are already included.
\end{proof}
The left side is the value of the removed input tokens; the right side is the lost cache discount plus any additional build cost. In Figure~\ref{fig:motivation}, removing 100 tokens loses 800 hits. The lost discount is $0.9\times800=720$ units, so the request costs 620 units more. The same identity explains why a longer representation can cost less: in the evolved math replay, SkillZip Pro Max sends 816 more tokens than SkillZip Pro but gains 1{,}520 hits, saving $0.9\times1{,}520-816=552$ units. Because later savings can repay an initial miss, the horizon also matters.

\begin{corollary}[Token-only boundary]
When $p_h=p_u$ and build costs are equal, the ranking depends only on total input tokens. The same holds when caching is disabled, whatever nominal price a cached token has.
\end{corollary}
At $\rho=1$ and equal build cost, SkillZip Pro Max and token-only selection share the token-count objective. With discounted hits, equal-length layouts can gain value through better reuse. Section~\ref{sec:policy} evaluates both cases.

\subsection{Edit Position, Token Boundaries, and Residency}
Suppose the first $d$ tokens of a request match a cached predecessor, so the first difference is at position $d+1$ under one-based indexing. With block size $b$, that predecessor supplies at most $b\lfloor d/b\rfloor$ reusable tokens, subject to the lookup cap. Another resident path may supply a longer match. An early edit can therefore prevent the request from reusing later blocks of its predecessor. Whole-request tokenization locates the first difference, including changes at joins and delimiters.

Within an order-independent region, placing stable instructions first can extend the reusable prefix. The fixed harness preserves role boundaries, tool-return positions, workflow order, and loading guards. Text after changing user content usually lacks a cross-task prefix match. The controlled study tests this placement directly (Section~\ref{sec:offline}).

Reuse also requires residency. The selector forks the same initial cache for every candidate and replays the full horizon, including migration misses and \mbox{later eviction.}

\subsection{Continual Updates and Repack Payback}
\label{sec:payback}
The mandatory source update is
\begin{equation}
 S_v=\operatorname{ApplyPatch}(S_{v-1},\Delta_v).
 \label{eq:sourcepatch}
\end{equation}
Every serving candidate is checked against the updated source. The \emph{keep} action integrates $\Delta_v$ locally into the previous representation, falling back to the current raw source if integration fails. Optional repacking is therefore separate from applying the mandatory update.

For intuition, suppose repacking incurs an additional build cost $K$, loses $L$ cost units of warm reuse, and then saves a constant $\delta>0$ per task. It pays back over $m$ tasks when
\begin{equation}
 m\delta>K+L.
 \label{eq:payback}
\end{equation}
Equation~\eqref{eq:payback} describes the constant-saving case. The selector uses full replay to account for changes in per-task savings caused by traffic, patches, and eviction. Migration loss $L$ is already included through cache misses in the request ledger, so it is not added a second time to Equation~\eqref{eq:objective}. Across successive updates, preserving prefixes avoids repeated migration misses; the gate compares serving cost plus build cost.

\subsection{Deterministic Replay and the Incumbent Baseline}
\begin{proposition}[Profile-relative replay correctness]
Given an initial state, serialized token IDs, event order, and deterministic transition function $\Phi_\theta$, replay uniquely determines every hit count and successor state.
\end{proposition}
\begin{proof}
The first transition is fixed by its inputs. If the state at step $t$ is fixed, Equation~\eqref{eq:transition} fixes both $H_t$ and $s_{t+1}$. Induction gives the full sequence.
\end{proof}
Deterministic replay makes cost comparisons reproducible from the same inputs. Section~\ref{sec:agreement} connects these comparisons with live input-token savings. Appendix~\ref{app:protocol} describes the corresponding counter-calibration interface.

\begin{corollary}[Incumbent-inclusive selection]
If the pool includes a valid incumbent, Equation~\eqref{eq:select} selects a candidate with an objective at most the \mbox{incumbent value.}
\end{corollary}
\begin{proof}
The incumbent is a member of the pool, so the selected minimum is at most its objective value.
\end{proof}
Including SkillZip Pro's representation provides a valid incumbent, with every alternative evaluated under the same workload and accounting rules. The cold-request evaluation retains SkillZip Pro's representation, while warm serving and update evaluations show additional savings from reusable prefixes and \mbox{selective repacking.}

\section{SkillZip Pro Max}
\label{sec:method}
\subsection{From Structural Compression to Serving-Cost Selection}
SkillZip factors repeated rules and procedures into shared structure while keeping exceptions explicit. SkillZip Pro applies this kernel across progressively loaded files, and SkillZip Pro Max adds a serving-cost ledger and selector. The output remains a directory of ordinary skill files accompanied by a compiler manifest.

\begin{figure*}[!t]
\centering\includegraphics[width=\textwidth]{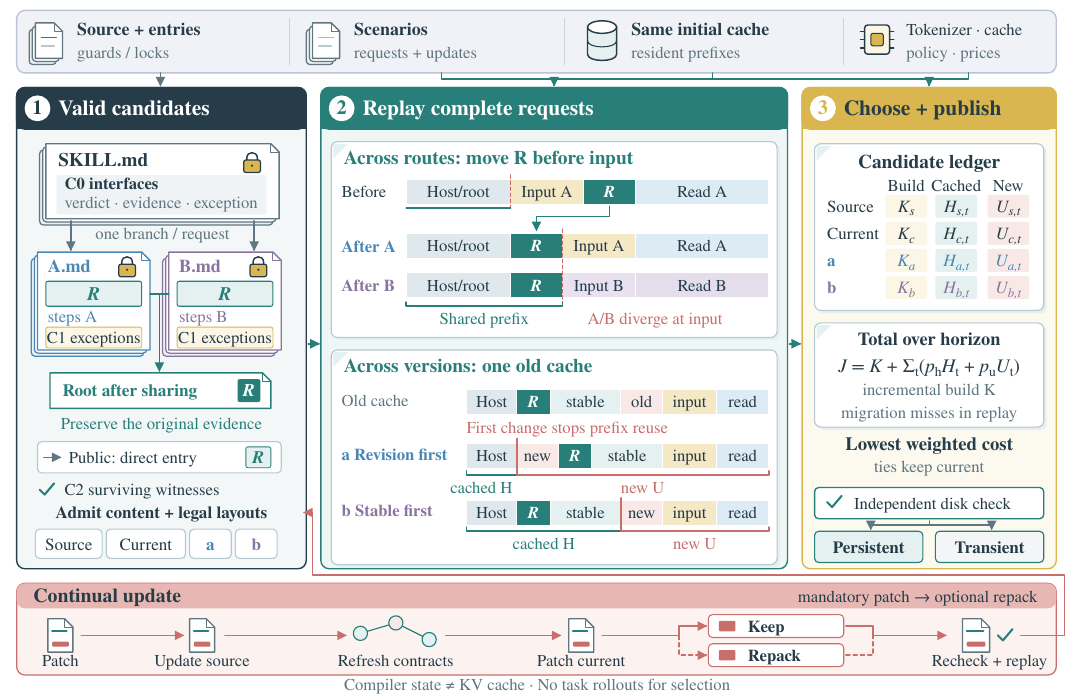}
\caption{\textbf{From shared rules to cache-aware publication.} Left: an unguarded rule $R$ shared by every private branch moves to the root; one branch is loaded per request. Unique steps, exceptions, and independent public support remain. Contract checks admit the source, a valid incumbent, and proposed alternatives. Middle: aligned requests show reuse across routes and versions. Each candidate replays the same scenarios from the same initial cache under one deployment profile; $H_t$ and $U_t$ count cached and new input. Reuse follows cache-block and residency rules. Right: selection adds incremental build cost, weights scenario costs, and keeps the incumbent on ties. Migration misses are included in replay. Bottom: patches update the source, contracts, and current representation before optional repacking. Selected files are checked from disk before publication. The two caches remain separate.}
\label{fig:overview}
\end{figure*}

Figure~\ref{fig:overview} shows the pipeline. After discovery and extraction identify the required content, graph transformations propose valid representations. Request replay prices each representation under the deployment profile, and the selected files are checked from disk before publication. The compiler records each removal's evidence and each selection's cost.

\subsection{Three Components and Their Interfaces}
The \emph{structural kernel} extracts contracts and proposes edits supported by surviving witnesses. The \emph{serving ledger} serializes requests and computes total, cached, and new tokens: $N$, $H$, and $U$. The \emph{lifecycle selector} then compares valid content, layout, and repack actions using the costs from replay. Structural checks determine which candidates are eligible.

The experiments isolate these components: a fixed candidate pool tests the scoring objective, legal reordering tests placement, and charged rebuilds test repack timing. Token-only selection receives the same expanded pool, allowing the comparison to isolate cache-aware scoring from the effect of a larger search space.

\subsection{Pricing Cache Reuse}
SkillZip Pro ranks representations by token exposure. SkillZip Pro Max combines input length and cache reuse in its serving-cost objective, with the ledger recording how each contributes to the cost.

\paragraph{How a prefix cache works}
A prefix cache reuses computation for the leading tokens shared with a resident request. vLLM identifies blocks through prefix-dependent keys, while SGLang organizes prefix matches in a radix tree. Our reference profiles use fixed token granularities to model these behaviors. Because identical text behind different prefixes receives different cache keys, editing an early token can prevent reuse of the later blocks. Existing cache entries may still serve requests using the old version.

\paragraph{The objective}
With $N$ input tokens, $H$ cache hits, and prices 1 and $\rho\in[0,1]$, input cost is
\[
  \mathrm{cost} \;=\; (N-H) + \rho H \;=\; N-(1-\rho)H.
\]
At fixed length, each extra hit saves $1-\rho$. Summing request costs and adding the incremental build cost gives Equation~\eqref{eq:objective}. The selector keeps the incumbent on a cost tie, while the rendering gate requires a higher hit rate without raising cost.

\subsection{Cache-Friendly Rendering}
\label{sec:render}
The rendering step finds unguarded instruction lines repeated in every private branch. When each request loads one branch, it already contains one copy of those lines. SkillZip Pro Max places a surviving copy in the common root and removes the branch copies, reducing inventory and allowing the reusable prefix to extend across routes. Complete-request tokenization measures the new input length, and cache replay measures the resulting saving.

Partially shared and guarded lines remain within their legal scope, and public entries keep copies reachable without loading the root. The rendering gate accepts a validated move when it raises the hit rate and costs no more than the incumbent. SkillZip Pro's layout provides the baseline: cold requests use that representation, while warm serving and updates gain further value from shared prefixes.

\paragraph{Persistent by default}
In \emph{persistent} mode, SkillZip Pro Max stores the compiled bundle and integrates each patch locally before optional repacking, allowing unchanged prefixes to remain reusable across updates. In \emph{transient} mode, the source stays unchanged and the compiler builds an entry-specific view whose valid state may be reused across calls. Our update studies use persistent publication.

\subsection{Adapting to External KV-Cache Systems}
\label{sec:externalcache}
The external-cache interface covers four cache policies: vLLM prefix caching, SGLang radix reuse, LMCache storage tiers, and Mooncake-style remote retrieval~\cite{kwon2023paged,zheng2024sglang,lmcache2024,qin2025mooncake}. Related serving systems include CacheBlend, DistServe, Splitwise, and ServerlessLLM~\cite{yao2025cacheblend,zhong2024distserve,patel2024splitwise,fu2024serverlessllm}. Four adaptations align the skill representation with these policies:
\begin{enumerate}
\item \textbf{Block alignment.} Padding aligns the stable prefix to a cache-block boundary, making full blocks reusable.
\item \textbf{Tier pinning.} The shared prefix receives hot-tier priority. Less-used branches reload persisted states from storage.
\item \textbf{Snapshot safety.} The selector includes snapshot migration cost when pricing a prefix rewrite and accepts changes with a positive net saving.
\item \textbf{Remote-pool awareness.} The profile prices its configured share of remote retrievals at the cross-node transfer rate.
\end{enumerate}
The extended per-request cost is
\[
 \mathrm{cost}=M_{\rm loc}\,p_{\rm comp}+M_{\rm rem}\,p_{\rm trans}+H_{\rm hot}\,p_{\rm read}+H_{\rm ssd}\,p_{\rm io}.
\]
Here $M_{\rm loc}$ and $M_{\rm rem}$ count locally computed and remotely retrieved tokens, while $H_{\rm hot}$ and $H_{\rm ssd}$ count tokens reused from GPU memory and storage. The profile also specifies any snapshot migration charge. The weighted terms express computation, transfer, and storage reuse in a common cost unit. Section~\ref{sec:externalresults} evaluates the \mbox{three cache configurations.}

\subsection{Two Deployment Lifecycles and Two Update Modes}
\begin{table}[!htbp]
\centering\small
\caption{\textbf{Four deployment modes, inherited from SkillZip Pro.} All modes use contracts from the current source and the same cost ledger.}
\label{tab:modes}
\begin{tabular}{@{}L{.19\columnwidth}L{.34\columnwidth}L{.34\columnwidth}@{}}
\toprule
 & One-shot & Continual \\
\midrule
Persistent & Compile a complete canonical bundle & Apply patches, update affected artifacts, optionally repack \\
Transient & Build an entry-specific disposable view & Reuse valid views; invalidate and rebuild affected views \\
\bottomrule
\end{tabular}
\end{table}
Persistent and transient modes specify storage lifetime, while one-shot and continual modes specify how updates are processed. Persistent compilation checks the complete published graph; a transient view is bound to its entry and host. Continual mode reuses valid records, refreshing changes.

\subsection{Shared Inputs and Persistent State}
Inputs include the source, entry declarations, locks, optional host guarantee, serializer, tokenizer, cache profile, search budget, and scenarios. A sidecar manifest records contracts, witnesses, digests, dependency maps, candidate scores, and publications. This compiler state never enters task prompts.

The compiler-view cache avoids repeated extraction and materialization, using keys that include the source version, entry, host digest, and configuration. The inference service owns a separate KV cache whose hits contribute to $H$. Either cache can hit while the other misses, so their counters and invalidation rules remain separate.

\subsection{The Shared Bundle Compiler}
\paragraph{Discovery and extraction}
Discovery resolves declared file references and classifies entries, after which extraction processes bounded chunks with headings and source spans. Protected interfaces and uncertain language remain verbatim. Cross-file matching uses typed contract records and protected literals; Appendix~\ref{app:implementation} gives the implementation details.

\paragraph{Candidate generation}
Candidates factor repeated rules and procedures while retaining exceptions, using host support, scoped sharing, or guarded capsules for cross-file edits. The pool also retains the unchanged source and any supplied valid incumbent. Layout edits stay within certified order-independent regions, with stable-first proposals guided by version diffs or supplied volatility labels. Source order and candidate identifiers make enumeration deterministic.

Search first generates structural alternatives, then legal layouts within the candidate budget. The controlled study evaluates all four candidates (Section~\ref{sec:offline}).

\paragraph{Admissibility before scoring}
Candidates are admitted when they preserve protected interfaces, locked bytes, loading guards, surviving witnesses, and discoverable public names and paths. Strict admission is the default; a declared legacy policy can record existing source defects. Validated candidates then proceed to pricing.

\paragraph{Request reconstruction and replay}
For each candidate, the ledger assembles and tokenizes complete requests, forks a common initial cache, and processes the scenario in order. Whole-request tokenization captures boundary changes caused by edits. Host and other common context remain included because they affect prefix matches.

\paragraph{Selection and overhead}
The selector minimizes Equation~\eqref{eq:select} and retains the incumbent on ties. $K$ accounts for the incremental build cost of each action; the lifecycle study expresses full rebuilds and local patches as token-equivalent charges. Candidate generation and replay have separate overhead counters. A robust option selects actions that improve \mbox{all declared scenarios.}

\subsection{One-Shot Compression}
\begin{algorithm}[!t]
\caption{One-shot SkillZip Pro Max compilation}
\label{alg:oneshot}
\begin{algorithmic}[1]
\Require Source $S$, valid incumbent $B_{\rm inc}$, profile $\theta$, scenarios $\Omega$, budget $c$
\State $(G,\mathcal C)\gets\operatorname{DiscoverExtract}(S)$
\State $A\gets\{S,B_{\rm inc}\}\cup\operatorname{StructuralCandidates}(G,\mathcal C,c)$
\State $A\gets A\cup\operatorname{LegalLayouts}(A,\mathcal C,c)$
\State $A\gets\operatorname{ContractAudit}(A,S,\mathcal C)$
\For{each $a\in A$}
  \State $J_a\gets\operatorname{ReplayFromCommonState}(a,\theta,\Omega)$
\EndFor
\State $a^*\gets\operatorname{SelectWithOverhead}(A,J)$
\State $D\gets\operatorname{MaterializeTemporary}(a^*)$
\If{$\operatorname{IndependentDiskAudit}(D,S,\theta)$ passes}
  \State \Return $\operatorname{AtomicPublish}(D,\text{manifest})$
\Else
  \State \Return current raw source with failure record
\EndIf
\end{algorithmic}
\end{algorithm}
Algorithm~\ref{alg:oneshot} builds a fresh graph and contract index, using $B_{\rm inc}=S$ when no compiled incumbent is supplied. Persistent publication checks the full graph; transient publication checks the selected entry closure and host assumptions. The manifest records the baseline, candidate pool, horizon, cache initialization, and validation decisions.

\subsection{Continual Compression: Cache-Aware Zip-on-Write}
Continual mode handles four patch types: \emph{Absorb} restates known knowledge, \emph{Refine} changes a rule or boundary, \emph{Extend} adds a case, and \emph{Refactor} changes organization. Each source patch refreshes its dependency closure, including shared witnesses, guards, and public entries.

\begin{algorithm}[!t]
\caption{Continual SkillZip Pro Max update}
\label{alg:continual}
\begin{algorithmic}[1]
\Require $S_{v-1},B_{v-1}$, sidecar $M$, patch $\Delta_v$, state $s$
\State $S_v\gets\operatorname{ApplyPatch}(S_{v-1},\Delta_v)$
\State $D\gets\operatorname{InvalidatedClosure}(M,\Delta_v,S_v)$
\State $M_v\gets\operatorname{RefreshContracts}(S_v,D,M)$
\State $B_{\rm keep}\gets\operatorname{IntegrateCurrentPatch}(B_{v-1},S_v,M_v)$
\If{mapping or validation fails} \State $B_{\rm keep}\gets S_v$ \EndIf
\State $A\gets\{B_{\rm keep},S_v\}\cup\operatorname{LocalRepack}(D,M_v)$
\State Check $A$ against $S_v$, including all public entries
\State Replay every valid action from the same state $s$
\State Select the lowest-cost valid action
\State Materialize, independently validate, and atomically publish
\end{algorithmic}
\end{algorithm}
Algorithm~\ref{alg:continual} reuses digest-identical contracts and revalidates changed dependencies. It always integrates the current patch locally. Library growth, traffic changes, or a scheduled interval can trigger a wider repack proposal, whose publication depends on the cost comparison.

Local integration makes a new exemption or tool requirement effective immediately in the current published representation. The gate then decides whether wider repacking offers a net benefit. Source validation and transaction records bind publication to the current patch.

\subsection{Cross-File Audit and Mode Selection}
Final validation reloads materialized files independently of candidate generation and checks references, entry independence, host support, guards, locks, interfaces, and correspondence with the ledger. The validated files are published as one atomic version, keeping the root and references consistent.

A transient view contains the selected entry closure and guaranteed host evidence, with any generated \texttt{\_host\_context.md} reachable from the entry. The ledger follows the entry's actual or declared reads, and direct-call checks verify public entries. The selector retains the current source closure when it is the lower-cost option.

\subsection{Harness-Agnostic Integration and Practical Cost}
The output file format is portable, while the cost profile describes the particular loader and harness. Integrators specify root placement, tool-return formatting, and entry guarantees; moving a reference into a system prompt requires a separate profile.

With $c$ candidates, $s$ scenarios, and $L$ tokens per scenario, tokenization and replay take $O(csL)$ work, plus candidate generation and validation. Digest reuse reduces repeated extraction and materialization. SkillZip Pro's reported deterministic kernel timing is about 0.21~s~\cite{skillzippro}. SkillZip Pro Max adds token-level replay to this kernel, and its portable token-only policy remains available for other cache configurations.

\section{Experiments}
\label{sec:experiments}
The experiments examine three sources of SkillZip Pro Max's savings: joint content and layout selection, shared-prefix reuse, and selective repacking. Benchmark runs measure task success and input reductions, cache evaluations explain the serving-cost gains, and continual-update studies show how those gains accumulate as the library grows.

\subsection{What We Ask}
\begin{itemize}
\item \textbf{Q1: What is saved, and what is preserved?} We report cost, structural checks, and task success (Section~\ref{sec:main}).
\item \textbf{Q2: Why does layout affect cost?} A controlled bundle separates content, order, and cache price (Section~\ref{sec:mechanism}).
\item \textbf{Q3: How much does cache-aware selection save?} We vary cache policies, capacities, and tariffs (Section~\ref{sec:beyondpro}).
\item \textbf{Q4: When does repacking pay?} We study update frequency, build cost, and continual growth (Section~\ref{sec:updates}).
\item \textbf{Q5: How stable are fidelity and token savings?} We test direct entries and additional models (Section~\ref{sec:fidelity}).
\end{itemize}

\subsection{Experimental Setup}
\label{sec:setup}
\paragraph{Benchmarks}
BFCL web search tests multi-hop tool use on a frozen response corpus~\cite{bfcl2025websearch}. LiveMathematicianBench tests mathematical reasoning on a dated snapshot; boxed answers use symbolic-equivalence checks~\cite{he2026livemathematicianbench}. SpreadsheetBench tests workbook manipulation, with success requiring all sandbox checks~\cite{ma2024spreadsheetbench}. Our live subsets contain \LiveMathN{} LiveMath tasks across four topics, \LiveBfclN{} BFCL tasks across three domains, and \LiveSsN{} spreadsheet tasks.

\paragraph{Skill bundles}
The \emph{evolved math library} contains a root, topic references, and a public subskill produced for LiveMath. BFCL and SpreadsheetBench use their corresponding evolved skills. \emph{pymatgen} and \emph{citation} are authored SkillsBench bundles. The \emph{triage library} is a six-route evaluation fixture with a twelve-line preamble repeated at different offsets. Its controlled duplication pattern makes the value of shared-prefix rendering directly observable. The \emph{production audit skill} is the audit bundle used in SkillZip Pro's evaluation; its ledger of 20 review lessons supplies a source-grounded update replay. A separate four-route controlled bundle supports the factorial study.

\paragraph{Models}
The primary API study uses Qwen3.6-Plus, with Qwen3.7-Max and Kimi K2.6 providing transfer checks. Temperature is 0, thinking is disabled, and each request has one completion. Provider usage counters report prompt and completion tokens. Runs use three agent turns, at most four lazy reads, identical task order, and paired task IDs. Bundles are compiled once and frozen before rollouts; the cold-request SkillZip Pro and SkillZip Pro Max conditions use the same SkillZip Pro artifact.

\paragraph{Baselines}
Methods share source versions, entry declarations, locks, and task budgets. \emph{No compression} serves the source; \emph{Root-only} compresses the root; \emph{Per-file} compresses files independently; and \emph{Flat} compresses their concatenation. We adapt SkillReducer per file~\cite{gao2026skillreducer} and compare with SkillZip Pro as the direct structural predecessor~\cite{skillzippro}.

Four replay controls isolate SkillZip Pro Max's components. \emph{Token-only} (the token-minimizing compressor, i.e., SkillZip Pro's objective) selects the candidate with the fewest complete-request tokens from the same pool. \emph{Cache-only} prices the structural pool without reordering, while \emph{Order-only} changes legal order without removing content~\cite{cacheweaver}. The \emph{CAPC-style} scoring control applies one pooled hit-rate discount~\cite{capc}. Update controls either patch locally or repack after every patch.

\paragraph{Cache evaluation}
Cache evaluations use complete-request tokenization with the pinned Qwen2.5 tokenizer~\cite{qwentokenizer}. The evaluator replays the same serialized requests from a common initial cache state, using each configuration's prefix-matching, capacity, and eviction rules. The external-cache evaluation also prices storage reloads, remote retrievals, and snapshot migration under their configured rates. Monetary input cost is calculated from the resulting new and cached token counts at the published input prices (the study's tariff). This common protocol supplies the cost and hit-rate fields throughout the cache studies.

\paragraph{Deployment regimes}
The common serving case is a bounded KV cache handling heterogeneous requests while the skill library keeps evolving, so cache pressure and update churn are present. The static, unbounded, update-free setting is an idle boundary case. The triage, audit, and external-cache studies measure the common regime; the source-warmed real-bundle replay below measures the boundary case.

\paragraph{Metrics}
\textbf{Input cost.} A request costs $U+\rho H$: $U$ new tokens at unit price and $H$ cache hits at price $\rho$. Cost reduction is $100(C_{\rm source}-C_{\rm method})/C_{\rm source}$. Positive values mean lower cost; negative values mean higher cost. Lifecycle studies add their configured build cost.
\textbf{Cache hit rate.} $H/N$ is the fraction of input tokens reused from the cache.
\textbf{Task success.} The benchmark checker determines the fraction of tasks solved, with comparisons paired by task ID. We use exact McNemar tests and 2{,}000-resample paired-bootstrap token intervals.
\textbf{Instruction-line coverage.} The lexical check counts source instruction lines recognizable in reachable output text. Contract checks verify instruction support, and benchmark success measures task behavior.
\textbf{Links and entries intact.} Structural checks verify file routes and public-entry discoverability and independence. A pass confirms that the checked links and public entries retain their required support.
Replay settings are deterministic design points, for which we report means, ranges, and counts of lower-cost settings.

\subsection{Main Results}
\label{sec:main}
\subsubsection{Lower cost with preserved routes and entries}
\label{sec:mainall}
Table~\ref{tab:mainall} compares all methods on three real bundles, using the same source for each comparison. Serving cost is measured from a cache warmed on the verbatim source, so each method pays for its own migration misses.

\paragraph{Cost and preservation together}
SkillZip Pro and SkillZip Pro Max pass the routing and public-entry checks on all three bundles in Table~\ref{tab:mainall}. \textbf{SkillZip Pro Max reduces cost by 9.2\%, 3.9\%, and 17.9\%, and retains 100\% instruction-line coverage on evolved math.} The three metrics capture complementary outcomes: input-cost savings, functional loading structure, and recognizable source instructions. The other methods show why all three matter. For example, SkillReducer cuts cost by 20.4\% on evolved math, but scores 0\% lexical line coverage and fails the public-entry check.

\begin{table*}[!t]
\centering\small
\caption{\textbf{Lower input cost with preserved loading structure.} Methods share the source, request stream, and source-warmed initial cache; $\rho=0.1$. Cost reduction is the percentage saved against the source. ``Yes'' means the routing and public-entry checks pass. Line coverage is the lexical share of source instructions recognizable in reachable output. SkillZip Pro Max's 9.2\% on evolved math means it serves at 90.8\% of source cost, with intact links and entries and 100\% line coverage.}
\label{tab:mainall}
\setlength{\tabcolsep}{2.5pt}
\begin{tabularx}{\textwidth}{@{}l*{3}{r c >{\raggedleft\arraybackslash}X}@{}}
\toprule
\multirow{2}{*}{Method} & \multicolumn{3}{c}{\textbf{Evolved math library}} & \multicolumn{3}{c}{\textbf{pymatgen}} & \multicolumn{3}{c}{\textbf{citation}} \\
\cmidrule(lr){2-4}\cmidrule(lr){5-7}\cmidrule(l){8-10}
 & \shortstack{Cost saved\\(\%)} & \shortstack{Routes /\\entries} & \shortstack{Line coverage\\(\%)}
 & \shortstack{Cost saved\\(\%)} & \shortstack{Routes /\\entries} & \shortstack{Line coverage\\(\%)}
 & \shortstack{Cost saved\\(\%)} & \shortstack{Routes /\\entries} & \shortstack{Line coverage\\(\%)} \\
\midrule
Root-only & 0.5 & Yes & 100 & $-0.8$ & No & 99 & 1.4 & No & 89 \\
Per-file & 2.0 & Yes & 100 & 4.5 & No & 98 & 10.7 & No & 86 \\
Flat concat & $-3.6$ & No & 100 & $-13.2$ & No & 98 & 1.6 & No & 96 \\
SkillReducer & 20.4 & No & 0 & 0.4 & Yes & 97 & 1.3 & Yes & 40 \\
SkillZip Pro & 3.4 & Yes & 100 & 3.9 & Yes & 99 & 17.9 & Yes & 87 \\
\rowcolor{SkillZipPaleBlue}SkillZip Pro Max & \resultnum{9.2} & Yes & 100 & 3.9 & Yes & 99 & 17.9 & Yes & 87 \\
\bottomrule
\end{tabularx}
\end{table*}

\begin{figure*}[tp]
\centering\includegraphics[width=\textwidth]{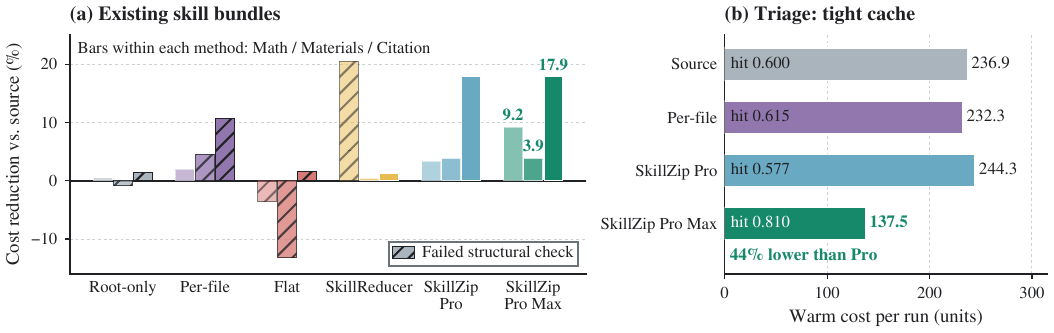}
\caption{\textbf{Serving-cost reductions on existing bundles and the triage library.} (a) Cost reduction against the source at $\rho=0.1$; hatching marks failed structural checks. (b) Warm cost per run under a tight cache, with hit rates inside the bars. The triage shared-prefix representation lowers cost by 44\% relative to SkillZip Pro.}
\label{fig:mainsavings}
\end{figure*}

Both methods pass structural checks and reduce cost on all three bundles. Their reductions on evolved math are 3.4\% and 9.2\%, respectively. They tie on pymatgen and citation because neither bundle has a universally repeated branch line for the rendering step (the idle boundary case).

The evolved math gain comes from improved reuse: SkillZip Pro Max gains 1{,}520 cache hits and raises the hit rate from \ProHitEvolved{} to \MaxHitEvolved{}. \emph{The additional cache discounts outweigh the 2.7\% increase in input length}, producing the net saving predicted by Equation~\eqref{eq:criterion}. Pricing each token as cached or new explains the serving-cost benefit.

\begin{takeawaybox}
\textbf{SkillZip Pro Max lowers cost while retaining the skill's loading structure.} It preserves routes and public entries on all three bundles and achieves cost reductions of 3.9--17.9\%.
\end{takeawaybox}

\begin{insightbox}{1}{Additional savings from shared prefixes}
Gathering repeated instructions into one prefix raises reuse across routes and provides SkillZip Pro Max's additional savings. This benefit is especially clear with scattered duplication, bounded caches, and \mbox{frequent skill updates.}
\end{insightbox}

\subsubsection{Live: task success and real input tokens}
\label{sec:live}
Table~\ref{tab:livemain} evaluates frozen bundles through the Qwen3.6-Plus API. SkillZip Pro and the SkillZip Pro Max cold-request condition use the same artifact, achieving observed success of 0.390 on LiveMath, 0.361 on BFCL, and 0.333 on SpreadsheetBench, compared with source values of 0.390, 0.250, and 0.306. Relative to the source, LiveMath has four gained and four lost tasks ($p=1.0$), BFCL has five gained and one lost, and SpreadsheetBench has one gained and none lost. \textbf{Provider-reported input tokens decrease by 6.2\%, 23.5\%, and 13.6\%, respectively}, with the LiveMath and BFCL token intervals excluding zero. These results show lower input use with retained task performance across the three benchmarks.

The baselines illustrate different trade-offs. Flat concatenation loads all text at once, increasing input by \LiveMathFlatPenaltyAbs\% on LiveMath and \LiveBfclFlatPenaltyAbs\% on BFCL while losing progressive routing. Its BFCL success is higher than the source, with paired $p=0.06$. SkillReducer reduces input by \LiveMathTokSR\% on LiveMath and 16.6\% on SpreadsheetBench, but has lower observed success on all three benchmarks. Per-file compression reduces LiveMath input by 11.8\% with success 0.317. These outcomes explain why task success, input use, and structural checks are reported together.

\begin{table*}[tp]
\centering\small
\caption{\textbf{Live task success and input reduction on Qwen3.6-Plus.} Success is the fraction of tasks solved. Input reduction compares provider-reported input with the source; positive values mean fewer tokens. Dashes mark unrun conditions. SkillZip Pro and SkillZip Pro Max's cold condition use the same artifact, and their rows report the shared artifact's measurements.}
\label{tab:livemain}
\begin{tabular}{@{}l rr rr rr@{}}
\toprule
 & \multicolumn{2}{c}{LiveMath} & \multicolumn{2}{c}{BFCL} & \multicolumn{2}{c}{Spreadsheet} \\
\cmidrule(lr){2-3}\cmidrule(lr){4-5}\cmidrule(lr){6-7}
Method & Success$\uparrow$ & Input saved$\uparrow$ & Success$\uparrow$ & Input saved$\uparrow$ & Success$\uparrow$ & Input saved$\uparrow$ \\
\midrule
Source (verbatim) & 0.390 & \,-- & 0.250 & \,-- & 0.306 & \,-- \\
Root-only \base & 0.329 & 4.9\% & 0.333 & 0.8\% & -- & -- \\
Per-file \base & 0.317 & 11.8\% & 0.250 & 0.9\% & -- & -- \\
Flat concat & 0.341 & $-32.1$\% & 0.389 & $-82.9$\% & -- & -- \\
SkillReducer & 0.366 & 16.0\% & 0.194 & 10.5\% & 0.250 & 16.6\% \\
\rowcolor{SkillZipPaleBlue}\method\ (cold) & 0.390 & 6.2\% & 0.361 & 23.5\% & 0.333 & 13.6\% \\
\pro & 0.390 & 6.2\% & 0.361 & 23.5\% & 0.333 & 13.6\% \\
\bottomrule
\end{tabular}
\end{table*}

\begin{figure*}[tp]
\centering\includegraphics[width=\textwidth]{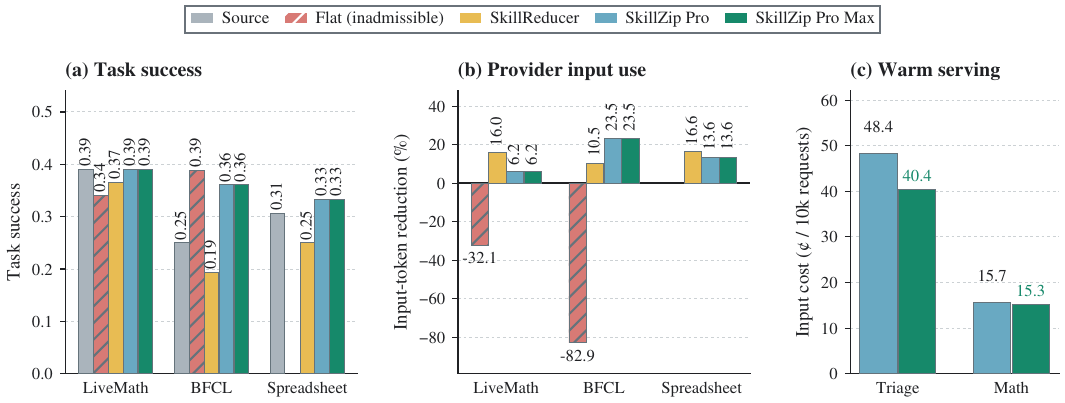}
\caption{\textbf{Retained task success, lower input use, and lower warm-serving cost.} (a,b) Live success and provider-reported input reductions; SkillZip Pro and SkillZip Pro Max share the cold-request artifact. Hatching identifies the inadmissible Flat representation. (c) Warm-cache evaluation priced at the study tariff: 40.4 versus 48.4 cents for triage and 15.3 versus 15.7 for evolved math per 10{,}000 requests.}
\label{fig:livemain}
\end{figure*}

\begin{takeawaybox}
\textbf{Compression reduces live input by 6.2--23.5\% with comparable task success.} Success matches the source on LiveMath and is higher on the tool-use and \mbox{spreadsheet benchmarks.}
\end{takeawaybox}

\subsection{Why the Savings Appear}
\label{sec:mechanism}
\subsubsection{Stable-first layout reduces cost at equal length}
\label{sec:offline}
The controlled bundle has four candidates: full or compact content, each with revision-first or stable-first order. Compact content removes an exact repeated block while retaining a literal copy. Reordered sections are declared independent, and references, public-entry text, schemas, and routes remain fixed. Full and compact roots contain 1{,}084 and 601 tokens, a 44.6\% reduction. All 260 candidate-version snapshots pass the structural checks.

Each scripted task issues two complete requests: an activation request with the user message, and a follow-up after a fixed file-read call and its tool response. Four routes cycle in equal proportion, including direct calls to the public subskill. The bundled Qwen2.5 tokenizer~\cite{qwentokenizer} and an explicit serializer produce the complete token sequences. The reference cache uses exact prefix-dependent block keys. It excludes the final token from lookup, inserts prompt blocks only, and is either unbounded or limited to 512 blocks with leaf-LRU eviction. The factorial design crosses two root positions (before or after the user message), block sizes $\{16,32\}$, two capacities, price ratios $\rho\in\{0,0.1,0.5,1\}$, revision intervals of $\{1,4,16\}$ tasks, and cold or warm starts. This gives 192 settings and 768 candidate replays of 64 tasks, two requests each. Warm starts prime the cache with the same four version-0 tasks. Every evaluated candidate applies the mandatory newer revisions.

Token-only selection minimizes input length and retains revision-first order on ties, while SkillZip Pro Max minimizes $U+\rho H$. Both use the same pool, requests, and initial cache. Building is free in this experiment; the update study adds declared build charges.

\begin{figure}[!b]
\centering\includegraphics[width=\columnwidth]{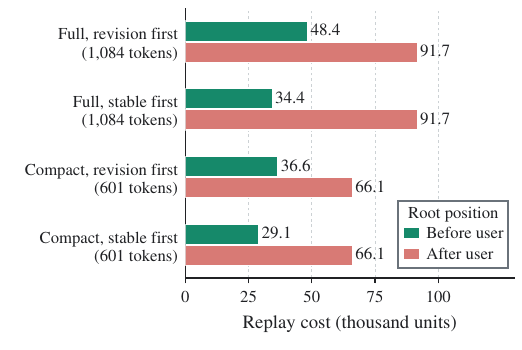}
\caption{\textbf{Same root length, different replay cost.} Four legal layouts are compared with the root before or after changing user text. For the two 601-token roots, stable-first order saves 21\% when the root comes first, reducing cost from 36.6 to 29.1 thousand units; the layouts tie when the root follows user text. Root token counts appear in the row labels. 64 tasks, cold start, 16-token blocks, unbounded cache, $\rho=0.1$, 4-task updates.}
\label{fig:cost}
\end{figure}
With the root before the user message, \textbf{compact-front costs 36.6 thousand units and compact-stable 29.1 thousand, although both roots contain 601 tokens.} Full-stable costs 34.4 thousand despite its longer root. Stable-first placement increases the number of reused tokens, giving compact-stable the lowest cost.

\begin{table}[tbp]
\centering\small
\caption{\textbf{Serving-cost saving of SkillZip Pro Max over token-only selection.} Each row summarizes 24 design settings with equal weight. ``Lower-cost settings'' counts strict reductions among the 24 settings; the range spans all 24.}
\label{tab:matrix}
\begin{tabular}{lrrrr}
\toprule
Root position & $\rho$ & \shortstack{Mean cost\\saved (\%)} & \shortstack{Saving\\range (\%)} & \shortstack{Lower-cost\\settings} \\
\midrule
Before user & 0.0 & 30.3 & 7.2--56.1 & 24/24 \\
Before user & 0.1 & 23.0 & 4.7--44.8 & 24/24 \\
Before user & 0.5 & 8.1 & 1.3--17.1 & 24/24 \\
Before user & 1.0 & 0.0 & 0.0--0.0 & 0/24 \\
After user & 0.0 & 0.0 & 0.0--0.0 & 0/24 \\
After user & 0.1 & 0.0 & 0.0--0.0 & 0/24 \\
After user & 0.5 & 0.0 & 0.0--0.0 & 0/24 \\
After user & 1.0 & 0.0 & 0.0--0.0 & 0/24 \\
\bottomrule
\end{tabular}

\end{table}
At $\rho=0.1$ with the root before the user message, \textbf{SkillZip Pro Max saves \AvgGain\% on average over 24 settings}, with a range of \MinGain--\MaxGain\% (Table~\ref{tab:matrix}). Because both selectors use the same candidate pool, this comparison isolates the effect of \mbox{cache-aware ranking.}

\begin{figure*}[tp]
\centering\includegraphics[width=\textwidth]{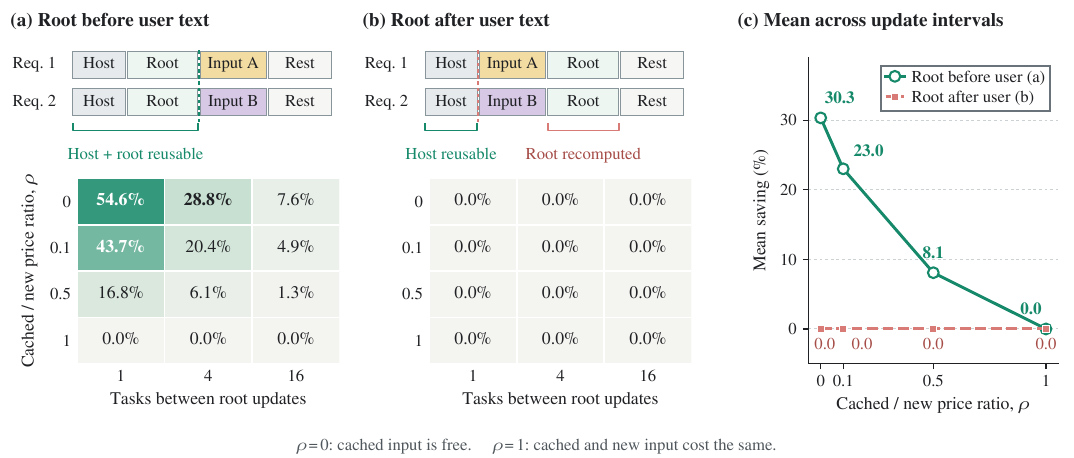}
\caption{\textbf{Reusable prefixes and discounted cache hits determine the additional saving.} All percentages compare SkillZip Pro Max with token-only selection. (a,b) Input A and Input B are different user messages in requests with identical host and root text. Only (a) includes the root in their shared prefix; the host remains reusable in both. ``Rest'' denotes the remaining request content. Each heatmap cell averages eight settings; (c) averages the three update intervals. Savings are largest for cheap cached input and frequent updates, and are exactly zero at $\rho=1$ or when user text precedes the root (Section~\ref{sec:analysis}).}
\label{fig:map}
\end{figure*}
Figure~\ref{fig:map} shows how the gain depends on reusable prefixes and discounted hits. Stable-first placement helps most when the root is shared across tasks and updates are frequent. \emph{When cached and new tokens have equal prices, the objective reduces to token count.} \emph{When the root follows changing user text, content compression supplies the input saving and the two compact orders tie.}

\begin{takeawaybox}
\textbf{Stable-first ordering makes the same compact content cheaper to serve.} A reusable prefix and discounted hits produce the additional saving. The price sweep follows this identity.
\end{takeawaybox}

\subsubsection{Joint content and layout selection}
\label{sec:policy}
Table~\ref{tab:policy} compares policies on identical replay records. No compression uses the full representation, and SkillZip Pro uses the token-minimum candidate in this pool. Cache-only keeps the structural pool's order but changes pricing, while Order-only keeps all content but changes placement.

\begin{table}[tbp]
\centering\small
\caption{\textbf{Serving-cost saving of SkillZip Pro Max against each policy.} Each cell averages the 24 settings of one root position and price ratio. Parentheses count the settings, out of 24, in which SkillZip Pro Max is strictly cheaper. Grey rows indicate ties with SkillZip Pro at equal prices or after changing user text.}
\label{tab:policy}
\setlength{\tabcolsep}{3pt}
\begin{tabular}{@{}cc rrrr@{}}
\toprule
\multirow{2}{*}{Root} & \multirow{2}{*}{$\rho$} & \multicolumn{4}{c}{Cost reduction (\%); lower-cost settings in parentheses} \\
\cmidrule(l){3-6}
 & & No comp. & SkillZip Pro & Cache-only & Order-only \\
\midrule
before & 0   & 43.3 (24) & 30.3 (24) & 30.3 (24) & 3.6 (24) \\
before & 0.1 & 41.3 (24) & \textbf{23.0} (24) & 23.0 (24) & 15.4 (24) \\
before & 0.5 & 34.7 (24) & 8.1 (24)  & 8.1 (24)  & 27.0 (24) \\
\rowcolor{PaleGray}
before & 1   & 30.3 (24) & 0.0 (0)   & 0.0 (0)   & 30.3 (24) \\
\rowcolor{PaleGray}
after  & 0.1 & 27.7 (24) & 0.0 (0)   & 0.0 (0)   & 27.7 (24) \\
\bottomrule
\end{tabular}
\end{table}

\textbf{SkillZip Pro Max is strictly cheaper than all compared policies in the 72 root-before-user settings with $\rho<1$.} Cache-only ties SkillZip Pro in this pool, while Order-only captures part of the saving. Compact content with stable-first placement gives the largest reduction. At $\rho=1$, or with the root after changing user text, SkillZip Pro Max ties SkillZip Pro. Both outcomes follow the cost-ranking rule (Section~\ref{sec:analysis}).

\begin{figure*}[tp]
\centering\includegraphics[width=\textwidth]{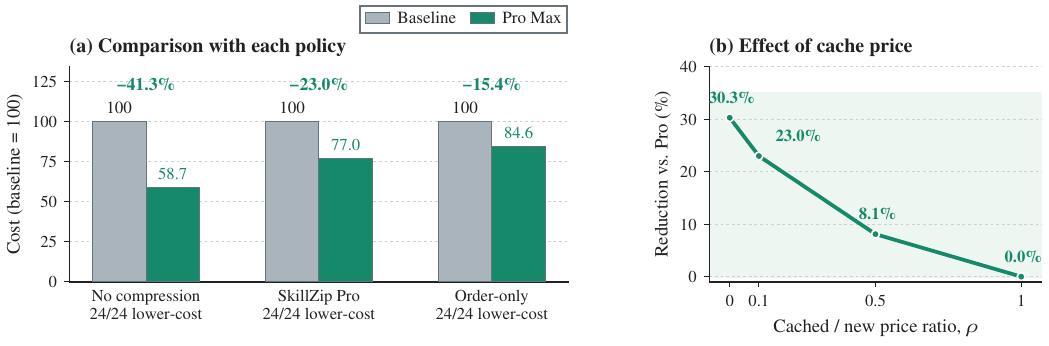}
\caption{\textbf{SkillZip Pro Max against every baseline.} (a) Mean serving cost over the 24 root-before-user settings at $\rho=0.1$, with each baseline normalized to 100 and SkillZip Pro Max (green) beside it. SkillZip Pro Max costs 59, 77, and 85 against no compression, token-only SkillZip Pro, and Order-only, and has lower cost in all 24 settings for each comparison. (b) The saving of SkillZip Pro Max over token-only SkillZip Pro as the price ratio varies. At $\rho=1$ the two objectives coincide and the saving is zero, as predicted.}
\label{fig:policy}
\end{figure*}

\begin{takeawaybox}
\textbf{Content and stable placement work together.} SkillZip Pro Max costs less than the compared policies in all 72 shared-prefix settings with discounted hits. It ties token-only SkillZip Pro when those cache-specific advantages are absent.
\end{takeawaybox}

\subsubsection{Stateful replay improves candidate selection}
\label{sec:pooled}
The pooled-hit-rate control discounts every candidate using the incumbent's hit rate. It chooses a costlier candidate than stateful replay in 72 of 96 root-before-user settings, with mean excess cost of 9{,}568 units and a maximum of 26{,}320. \emph{Replay accounts for how each edit affects matches and residency.}

\begin{insightbox}{2}{Replay reveals each candidate's reuse}
A candidate's hit rate depends on how its edits affect prefix matches and residency. A scorer that reuses the current pooled hit rate picked a costlier bundle in 72 of 96 settings. Replay follows the candidate's complete request stream.
\end{insightbox}

\subsection{Additional Savings Relative to SkillZip Pro}
\label{sec:beyondpro}
\subsubsection{Cost savings on progressively loaded bundles}
\label{sec:realbundles}
We next replay the three existing bundles in Table~\ref{tab:mainall} with the same tokenizer and reference cache. The declared routes cover every reference and public entry, and all methods start source-warmed so the ledger counts migration misses.

\begin{table}[tbp]
\centering\small
\caption{\textbf{Existing bundles under a source-warmed cache, $\rho=0.1$.} Cost saved is relative to the listed source cost for the same request stream. Hit fraction is reused input divided by total input. Shared-prefix rendering adds reuse on evolved math; selection retains the SkillZip Pro layout on pymatgen and citation.}
\label{tab:realbundles}
\setlength{\tabcolsep}{4pt}
\begin{tabular}{@{}lrr@{}}
\toprule
Method & Cost saved & Hit fraction \\
\midrule
\multicolumn{3}{@{}l}{Evolved math: source cost 9{,}402} \\
SkillZip Pro & \ProSaveEvolved\% & \ProHitEvolved \\
SkillZip Pro Max & \resultnum{\MaxSaveEvolved\%} & \resultnum{\MaxHitEvolved} \\
\midrule
\multicolumn{3}{@{}l}{pymatgen: source cost 251{,}717} \\
SkillZip Pro & 3.9\% & 0.793 \\
SkillZip Pro Max & 3.9\% & 0.793 \\
\midrule
\multicolumn{3}{@{}l}{citation: source cost 436{,}787} \\
SkillZip Pro & 17.9\% & 0.796 \\
SkillZip Pro Max & 17.9\% & 0.796 \\
\bottomrule
\end{tabular}
\end{table}

SkillZip Pro Max reduces input cost by 3.9--17.9\% across the three bundles. Steady-state hit rates of about 0.77--0.80 mean that many removed tokens would have been discounted hits. The additional gain over SkillZip Pro occurs on evolved math, where branches share instructions; the two authored bundles retain the SkillZip Pro layouts.

\subsubsection{Cache behavior across inference platforms}
\label{sec:cacheplat}
The cache-platform evaluation applies the common replay protocol to four configurations at $\rho=0.1$: vLLM policies with 16- or 32-token blocks and LRU eviction, a radix-prefix configuration with 8-token granularity for SGLang-style reuse, and a no-cache control that charges the \mbox{full input price.}

\begin{table}[tbp]
\centering\small
\caption{\textbf{Evolved math across cache configurations.} Hit is the cached-input fraction; warm is normalized input cost per run. SkillZip Pro Max has lower warm cost on all three tested caching profiles. Inventory falls from \ProColdPlat{} to \MaxColdPlat{} tokens. The no-cache control prices the same frozen artifacts with all input charged as new. Hit and Cost share the steady-state stream. Labels give granularity; Radix denotes SGLang.}
\label{tab:cacheplat}
\setlength{\tabcolsep}{2.5pt}
\begin{tabular*}{\columnwidth}{@{\extracolsep{\fill}}lrrrrrr@{}}
\toprule
\shortstack[l]{Cache\\profile} & \multicolumn{2}{c}{Source} & \multicolumn{2}{c}{\shortstack{SkillZip\\Pro}} & \multicolumn{2}{c}{\cellcolor{SkillZipPaleBlue}\shortstack{SkillZip\\Pro Max}} \\
\cmidrule(lr){2-3}\cmidrule(lr){4-5}\cmidrule(lr){6-7}
 & Hit$\uparrow$ & Cost$\downarrow$ & Hit$\uparrow$ & Cost$\downarrow$ & Hit$\uparrow$ & Cost$\downarrow$ \\
\midrule
vLLM (16) & 0.968 & 35.8 & \ProHitPlat & \ProWarmPlat & \resultnum{\MaxHitPlat} & \resultnum{\MaxWarmPlat} \\
vLLM (32) & 0.924 & 46.6 & 0.936 & 41.8 & \resultnum{0.948} & \resultnum{39.6} \\
Radix (8) & 0.989 & 30.4 & 0.989 & 29.2 & \resultnum{0.993} & \resultnum{28.8} \\
\midrule
No cache & --- & 277 & --- & 265 & --- & 270 \\
\bottomrule
\end{tabular*}
\end{table}

\begin{takeawaybox}
\textbf{SkillZip Pro Max has lower warm cost on all three tested caching profiles.} The improvement holds for vLLM with 16- or 32-token blocks and an SGLang-style radix tree. With 16-token blocks, gathering repeated branch instructions into the common prefix raises the hit rate from \ProHitPlat{} to \MaxHitPlat{} and lowers warm cost from \ProWarmPlat{} to \MaxWarmPlat{} per run.
\end{takeawaybox}

SkillZip Pro Max has lower warm cost than SkillZip Pro on all three caching profiles. With 16-token blocks, hit rate rises from \ProHitPlat{} to \MaxHitPlat{} and cost falls from \ProWarmPlat{} to \MaxWarmPlat{} units per run. Inventory falls from \ProColdPlat{} to \MaxColdPlat{} tokens. The 16-token configuration gives finer prefix alignment than the 32-token one. The no-cache control gives 270 units for the cache-tuned artifact and 265 for SkillZip Pro. No-cache selection can retain the SkillZip Pro incumbent.

\subsubsection{Shared-prefix rendering delivers a large triage gain}
\label{sec:supportcase}
The triage fixture tests a larger shared block: six topic files repeat a twelve-line operational preamble at different offsets. SkillZip Pro retains these copies, while SkillZip Pro Max's line-level rendering step moves one shared copy to the common prefix. This controlled case shows how scattered duplication increases inventory and cache pressure.

\begin{figure*}[tp]
\centering\includegraphics[width=\textwidth]{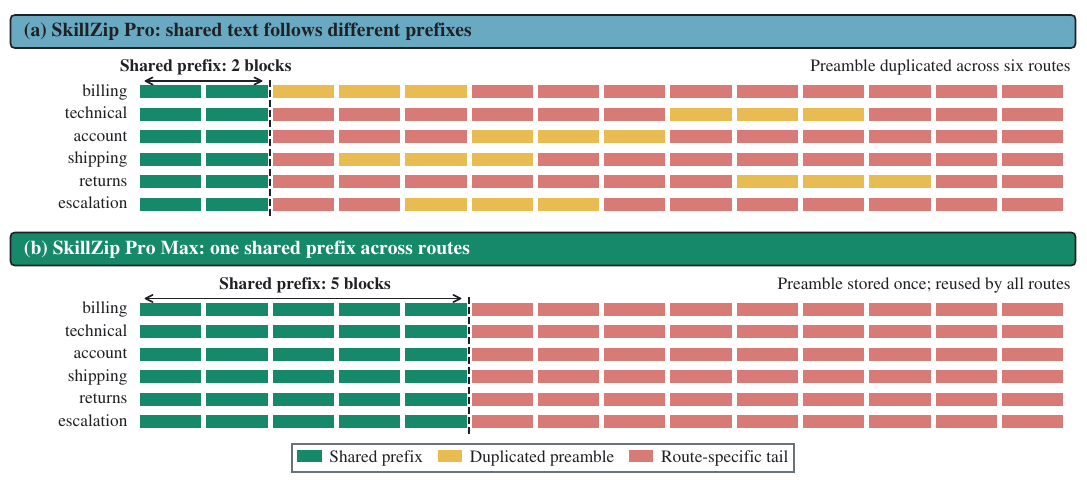}
\caption{\textbf{How cache-friendly rendering changes what the cache can reuse} (evolved triage library, six routes). \emph{Top (SkillZip Pro):} the same preamble (yellow) appears at a different position in each branch. Each block's cache key depends on its content \emph{and everything before it}, so requests can share a block only when their prefixes agree. All routes share the root (green) and then diverge. The identical preamble therefore is cached separately for each route, and the six copies compete for the bounded cache and evict one another. \emph{Bottom (SkillZip Pro Max):} the preamble moves into the root prefix. Every request begins with the root and preamble, which are cached once and reused by all six routes; only the short topic tail (coral) remains route-specific.}
\label{fig:rendercase}
\end{figure*}

\begin{table*}[tp]
\centering\small
\caption{\textbf{Shared-prefix rendering improves triage cost and cache reuse.} Inventory counts packaged text tokens. Line coverage is the lexical share of recognizable source instructions; routing is the preserved-route fraction; the entry check verifies public entries. Hit is cached-input fraction and cost is warm serving cost per run. The cache uses 32-token blocks with $\rho=0.1$.}
\label{tab:supportmethods}
\setlength{\tabcolsep}{5pt}
\begin{tabularx}{\textwidth}{@{}l*{6}{>{\raggedleft\arraybackslash}X}@{}}
\toprule
 & & \multicolumn{3}{c}{Structure preservation} & \multicolumn{2}{c}{Warm serving} \\
\cmidrule(lr){3-5}\cmidrule(lr){6-7}
Method & Inventory$\downarrow$ & Coverage$\uparrow$ & Routing$\uparrow$ & Public entries & Hit$\uparrow$ & Cost$\downarrow$ \\
\midrule
\rowcolor{SkillZipPaleGray}Source (verbatim) & \SupportSrcCold & 1.000 & 1.000 & pass & 0.600 & 236.9 \\
Root-only & 208 & 0.077 & \textbf{0.000} & pass & 0.769 & 35.2 \\
Per-file & 2082 & 1.000 & 1.000 & pass & 0.615 & 232.3 \\
Flat concat & 2036 & 1.000 & \textbf{0.000} & pass & 0.812 & 250.4 \\
SkillZip Pro & \SupportProCold & 1.000 & 1.000 & pass & \SupportProHitV & \SupportProWarmV \\
\rowcolor{SkillZipPaleBlue}SkillZip Pro Max & \resultnum{\SupportMaxCold} & 1.000 & 1.000 & pass & \resultnum{\SupportMaxHitV} & \resultnum{\SupportMaxWarmV} \\
\bottomrule
\end{tabularx}
\end{table*}

Under the tight 32-token-block cache, SkillZip Pro Max reduces inventory from \SupportProCold{} to \SupportMaxCold{} tokens, raises the hit rate from \SupportProHitV{} to \SupportMaxHitV{}, and \textbf{lowers warm cost by 44\%, from \SupportProWarmV{} to \SupportMaxWarmV{} units.} Its preservation scores remain equal to SkillZip Pro's. Root-only has lower cost but loses topic routes. Flat concatenation has a higher hit rate but no progressive routing and costs 250.4 units. Candidate ranking therefore considers cost together with \mbox{structural checks.}

\begin{table}[!t]
\centering\small
\caption{\textbf{The evolved triage library across cache mechanisms} (tight cache; hit rate and warm serving cost per run). SkillZip Pro Max has the highest hit rate on every vLLM mechanism and ties on radix, with the lowest warm cost on every vLLM configuration; on radix it ties the cost of SkillZip Pro. Steady-state. Larger blocks amplify the difference in these tested profiles: reuse requires a longer aligned prefix, which shared-prefix rendering supplies. Labels give granularity; Radix denotes SGLang.}
\label{tab:supportplat}
\setlength{\tabcolsep}{2.5pt}
\begin{tabular*}{\columnwidth}{@{\extracolsep{\fill}}lrrrrrr@{}}
\toprule
\shortstack[l]{Cache\\profile} & \multicolumn{2}{c}{Source} & \multicolumn{2}{c}{\shortstack{SkillZip\\Pro}} & \multicolumn{2}{c}{\cellcolor{SkillZipPaleBlue}\shortstack{SkillZip\\Pro Max}} \\
\cmidrule(lr){2-3}\cmidrule(lr){4-5}\cmidrule(lr){6-7}
 & Hit$\uparrow$ & Cost$\downarrow$ & Hit$\uparrow$ & Cost$\downarrow$ & Hit$\uparrow$ & Cost$\downarrow$ \\
\midrule
vLLM (16) & 0.797 & 145.7 & 0.792 & 145.9 & \resultnum{0.868} & \resultnum{111.1} \\
vLLM (32) & 0.600 & 236.9 & \SupportProHitV & \SupportProWarmV & \resultnum{\SupportMaxHitV} & \resultnum{\SupportMaxWarmV} \\
vLLM (64) & 0.373 & 342.5 & 0.420 & \SupportProWarmVBig & \resultnum{0.776} & \resultnum{\SupportMaxWarmVBig} \\
Radix (8) & 0.895 & 100.1 & 0.900 & 96.7 & \resultnum{0.900} & 96.7 \\
Radix (4) & 0.950 & 74.9 & 0.951 & 73.3 & \resultnum{0.951} & 73.3 \\
\midrule
No cache & --- & 515.3 & --- & 508.3 & --- & 508.3 \\
\bottomrule
\end{tabular*}
\end{table}

\begin{figure*}[tp]
\centering
\includegraphics[width=\textwidth]{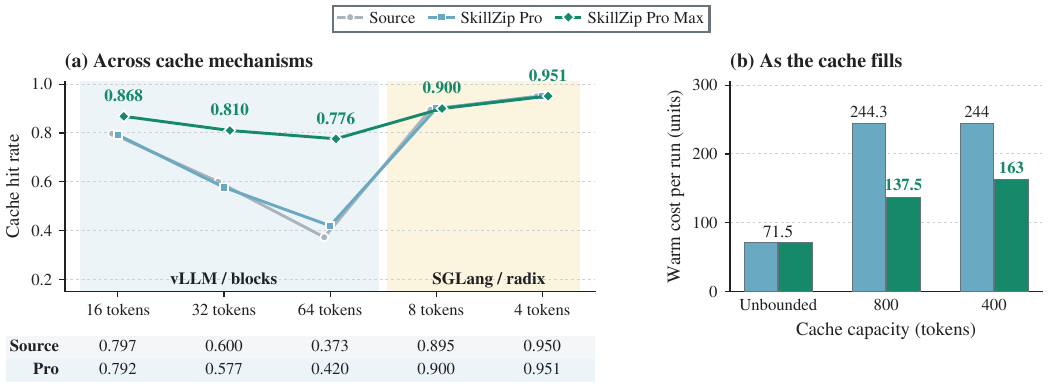}
\caption{\textbf{The evolved triage library across cache mechanisms and cache sizes.} \textbf{(a)} hit rate per cache mechanism (tight cache); SkillZip Pro Max is highest on every vLLM mechanism and ties on radix. Steady-state. \textbf{(b)} warm serving cost on vLLM with 32-token blocks as the cache shrinks. With an unbounded cache the warm costs tie at 71.5 units. Once the cache must evict, the six preamble copies of SkillZip Pro evict one another and its cost jumps, while the single copy of SkillZip Pro Max stays resident. The bounded-cache conditions expose the saving from storing one shared prefix rather than separate copies.}
\label{fig:cachecap}
\end{figure*}

The cache sweep shows how capacity affects the gain. \emph{With an unbounded cache, warm costs tie at 71.5 units}; under eviction pressure, the shared prefix reduces competition among repeated copies. With 64-token blocks, cost falls from \SupportProWarmVBig{} to \SupportMaxWarmVBig{} units, a 52\% reduction. The finer radix configurations give SkillZip Pro Max higher hit rates, while the two methods have equal costs. Length and reuse jointly determine the cost.

\begin{takeawaybox}
\textbf{A shared prefix reduces duplication and eviction pressure.} In the triage fixture, inventory falls from \SupportProCold{} to \SupportMaxCold{} tokens and warm serving cost falls 44\%. SkillZip Pro and SkillZip Pro Max retain \mbox{equal structural scores.}
\end{takeawaybox}

\subsubsection{Shared prefixes reduce tariff-priced input cost}
\label{sec:realbilling}
The monetary evaluation prices input at the published input prices: \$0.26 per million new tokens and \$0.052 per million cached tokens, giving $\rho=0.2$. The replay uses 16-token blocks and an 800-token cache. Cost is the sum of new and cached input charges, reported in cents per 10{,}000 requests. This isolates the input component affected by skill representation.

\begin{table}[!t]
\centering\small
\caption{\textbf{Lower input cost at the published input prices.} Values are cents per 10{,}000 requests, calculated from new and cached input. Cached input costs 20\% of new input. The cache uses 16-token blocks and an 800-token capacity. ``No cache'' prices all input as new. The last column reports the structural checks.}
\label{tab:realbilling}
\setlength{\tabcolsep}{4pt}
\begin{tabular}{@{}lrrrrc@{}}
\toprule
 & \multicolumn{2}{c}{Triage library$\downarrow$} & \multicolumn{2}{c}{Math library$\downarrow$} & \\
\cmidrule(lr){2-3}\cmidrule(lr){4-5}
Method & Cached & No cache & Cached & No cache & Audit \\
\midrule
Source   & 48.6 & 134.0 & 16.3 & 72.0 & \cmark \\
Per-file & 48.8 & 135.3 & 15.4 & 71.1 & \cmark \\
Flat     & 110.0 & 529.4 & 31.7 & 144.8 & \xmark \\
SkillZip Pro & 48.4 & 132.2 & 15.7 & 68.9 & \cmark \\
\rowcolor{SkillZipPaleBlue}SkillZip Pro Max & \resultnum{40.4} & 132.2 & \resultnum{15.3} & 70.2 & \cmark \\
\bottomrule
\end{tabular}
\end{table}

\begin{figure}[!htbp]
\centering\includegraphics[width=\columnwidth]{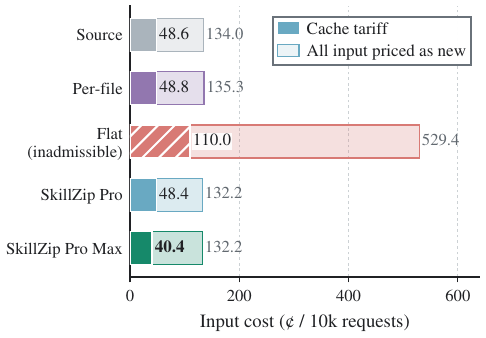}
\caption{\textbf{The shared prefix lowers triage input cost by 17\%.} The tariff-priced cache evaluation gives 40.4 versus SkillZip Pro's 48.4 cents per 10{,}000 requests. Pale bars price all input as new; solid bars discount cached input to 20\% of new-input price. Hatching marks the inadmissible Flat representation. The no-cache costs tie.}
\label{fig:realbilling}
\end{figure}

At the study tariff, SkillZip Pro Max \textbf{reduces triage input cost by 17\%, from 48.4 to 40.4 cents per 10{,}000 requests}, and evolved math cost from 15.7 to 15.3 cents. The common prefix increases the amount of input billed at the discounted rate. Triage costs are equal at 132.2 cents without caching, linking the monetary gain directly to prefix reuse.

\begin{takeawaybox}
\textbf{Cache-friendly rendering translates into lower input charges.} At the study's $\rho=0.2$ tariff, SkillZip Pro Max saves 17\% against SkillZip Pro on triage and gives the lowest cost among \mbox{structurally valid bundles.}
\end{takeawaybox}

\begin{insightbox}{3}{Prefix reuse reduces input charges}
The shared prefix makes more input eligible for the cached-token price. The triage evaluation turns that reuse into a 17\% input-cost reduction while retaining the same source instructions.
\end{insightbox}

\subsubsection{External KV-cache systems: vLLM, LMCache, and Mooncake}
\label{sec:externalresults}
The external-cache evaluation compares the source, unadapted SkillZip Pro, and adapted SkillZip Pro Max on the triage library. A common 600-token hot tier provides three cache configurations: vLLM prefix caching, an added LMCache storage tier, and an added Mooncake-style remote pool. The evaluator replays each configuration's cache transitions and prices compute, storage reload, and transfer using the cost function in Section~\ref{sec:externalcache}. This measures the combined benefit of prefix shaping and cache-aware adaptations.

\begin{table}[tbp]
\centering\small
\caption{\textbf{SkillZip Pro Max reduces cost across the external-cache evaluation.} All configurations use a 600-token hot tier. Cost combines compute, storage-load, and transfer weights. Hit is the reused-input fraction, and prefill work is the weighted work required before generation. SkillZip Pro is unadapted; SkillZip Pro Max uses the cache adaptations. It gives the lowest cost and prefill work on all three.}
\label{tab:externalcache}
\setlength{\tabcolsep}{3pt}
\begin{tabularx}{\columnwidth}{@{}Xrrr@{}}
\toprule
Method & \shortstack{Weighted\\cost$\downarrow$} & Hit$\uparrow$ & \shortstack{Prefill\\work$\downarrow$} \\
\midrule
\multicolumn{4}{@{}l}{\textbf{vLLM hot tier}} \\
Source & 327.6 & 0.404 & 306.8 \\
SkillZip Pro & 335.0 & 0.378 & 315.8 \\
\rowcolor{SkillZipPaleBlue}SkillZip Pro Max & \resultnum{133.4} & \resultnum{0.819} & \resultnum{91.8} \\
\midrule
\multicolumn{4}{@{}l}{\textbf{vLLM + LMCache}} \\
Source & 155.8 & 0.881 & 135.0 \\
SkillZip Pro & 158.2 & 0.876 & 139.0 \\
\rowcolor{SkillZipPaleBlue}SkillZip Pro Max & \resultnum{82.0} & \resultnum{0.964} & \resultnum{40.4} \\
\midrule
\multicolumn{4}{@{}l}{\textbf{vLLM + LMCache + Mooncake}} \\
Source & 137.4 & 0.881 & 116.6 \\
SkillZip Pro & 139.2 & 0.876 & 120.0 \\
\rowcolor{SkillZipPaleBlue}SkillZip Pro Max & \resultnum{76.5} & \resultnum{0.964} & \resultnum{34.9} \\
\bottomrule
\end{tabularx}
\end{table}

\begin{figure*}[tp]
\centering\includegraphics[width=\textwidth]{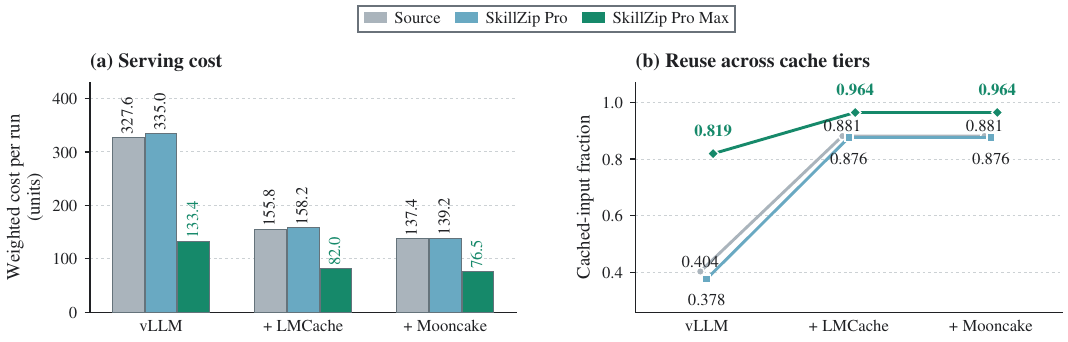}
\caption{\textbf{Prefix shaping adds savings across external-cache configurations.} On the triage library with a 600-token hot tier, adapted SkillZip Pro Max reduces weighted cost by 45--60\% relative to unadapted SkillZip Pro. Storage tiers and remote retrieval benefit every method, while SkillZip Pro Max's shared prefix supplies additional reuse.}
\label{fig:externalcache}
\end{figure*}

In the external-cache evaluation, SkillZip Pro Max costs 133.4 units with vLLM, 82.0 with the LMCache tier, and 76.5 with the added remote pool. SkillZip Pro costs 335.0, 158.2, and 139.2 units, respectively. \textbf{The cost reductions are 60\%, 48\%, and 45\%.} SkillZip Pro Max also raises hit rates to 0.819--0.964 and reduces prefill work to 34.9--91.8 units. Storage and remote retrieval recover evicted states for all methods. SkillZip Pro Max complements them by keeping the universally shared prefix reusable across routes.

\begin{takeawaybox}
\textbf{SkillZip Pro Max adds 45--60\% cost savings across external-cache configurations.} A stable shared prefix complements storage reuse and remote retrieval, producing the lowest weighted cost in each evaluation.
\end{takeawaybox}

\begin{insightbox}{4}{Prefix shaping complements KV managers}
Cache managers recover previously computed states, and prefix shaping makes those states reusable by more requests. Together, these mechanisms allow SkillZip Pro Max to retain a 45--48\% cost reduction after adding the storage tier and remote pool.
\end{insightbox}

\subsubsection{A production audit skill under lesson updates}
\label{sec:auditskill}
The production audit skill judges intellectual-property violations for an e-commerce audit point. It contains 31{,}256 source tokens and records its review lessons in a ledger, EXP-001 to EXP-020. In one frozen version, every request starts with the same root, and the three references share no line to render; the two compiled artifacts differ by 113 tokens and reuse the same root prefix. They differ during updates, because each lesson adds root rules and a full rebuild rewrites the cached root.

We reconstruct an update replay from the skill's existing lessons. Version~0 omits the six newest lessons; each patch restores one lesson with its root rules, and the sixth yields the production skill byte for byte. Requests are the accuracy-probe prompts. Patches 1--5 arrive every four audits, the update study's shorter interval. We also test eight- and sixteen-audit intervals. Patch~6 yields the production version, which serves the 77 audit scenarios. SkillZip Pro rebuilds after every patch; SkillZip Pro Max chooses among local patches, stable-first repacks, and a full repack (Appendix~\ref{app:protocol}).

\begin{table*}[tp]
\centering\small
\caption{\textbf{Lower production-audit cost across lesson updates, with retained binary accuracy.} Patches 1--5 arrive every four audits; patch~6 yields the production version, which serves the 77 audit scenarios. The update-window columns cover the 20 audits after patches 1--5: hit is the cached-input fraction, prefill counts new input tokens, cost uses $\rho=0.1$ units, and input cost uses the study tariff in cents. All costs are per audit. Cost and lifecycle cost include build charges; input cost prices serving tokens only. Lifecycle cost covers all 97 audits. Tokens count the final inventory, and accuracy (percent) scores the final artifacts on 77 API probes.}
\label{tab:auditskill}
\setlength{\tabcolsep}{4pt}
\begin{tabularx}{\textwidth}{@{}l*{8}{>{\raggedleft\arraybackslash}X}@{}}
\toprule
 & & \multicolumn{4}{c}{Update window (patches 1--5)} & & \multicolumn{2}{c}{Accuracy (\%)$\uparrow$} \\
\cmidrule(lr){3-6}\cmidrule(l){8-9}
Method & Tokens$\downarrow$ & Hit$\uparrow$ & Prefill$\downarrow$ & Cost$\downarrow$ & Input cost$\downarrow$ & Lifecycle$\downarrow$ & Binary & Strict \\
\midrule
\rowcolor{SkillZipPaleGray}Source & 31256 & 0.838 & 4169 & 6319 & 0.2202 & 4041 & 81.82 & 75.32 \\
SkillZip Pro & 10570 & 0.822 & 1641 & 2898 & 0.0820 & 1590 & 81.82 & 76.62 \\
\rowcolor{SkillZipPaleBlue}SkillZip Pro Max & \resultnum{10457} & \resultnum{0.900} & \resultnum{940} & \resultnum{2195} & \resultnum{0.0684} & \resultnum{1459} & 81.82 & 76.62 \\
\bottomrule
\end{tabularx}
\end{table*}

\begin{figure*}[tp]
\centering\includegraphics[width=\textwidth]{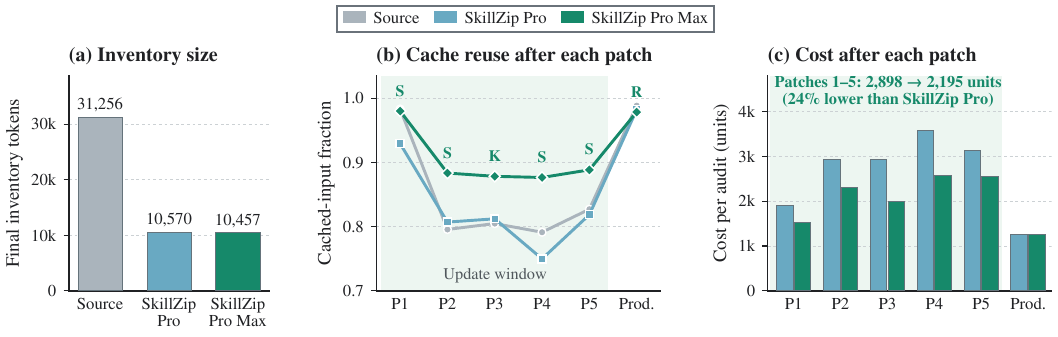}
\caption{\textbf{SkillZip Pro Max keeps the audit skill's cached prefix through lesson updates.} (a) Final inventory. (b) Cached-input fraction after each patch; letters mark SkillZip Pro Max's action: S, stable-first repack; K, local patch; R, full repack. (c) Cost per audit, including build charges. SkillZip Pro rebuilds rewrite the start of the root; SkillZip Pro Max's stable-first actions keep it cached until the production repack.}
\label{fig:auditskill}
\end{figure*}

During the update window, SkillZip Pro Max raises the cached-input fraction from 0.822 to 0.900 and cuts prefill from 1{,}641 to 940 tokens per audit (Table~\ref{tab:auditskill}). \textbf{Its cost is 24\% lower than SkillZip Pro's and 65\% lower than the source's}, and tariff-priced input falls by 17\%. After a root patch, a SkillZip Pro rebuild rewrites the start of the root, so the next request recomputes 6{,}521--9{,}215 tokens; SkillZip Pro Max keeps the root cached and recomputes 3{,}917--4{,}657 (Figure~\ref{fig:auditskill}). Eager SkillZip Pro Max rebuilds cost 2{,}955 units per audit, so the saving comes from the update gate.

\begin{figure*}[tp]
\centering\includegraphics[width=\textwidth]{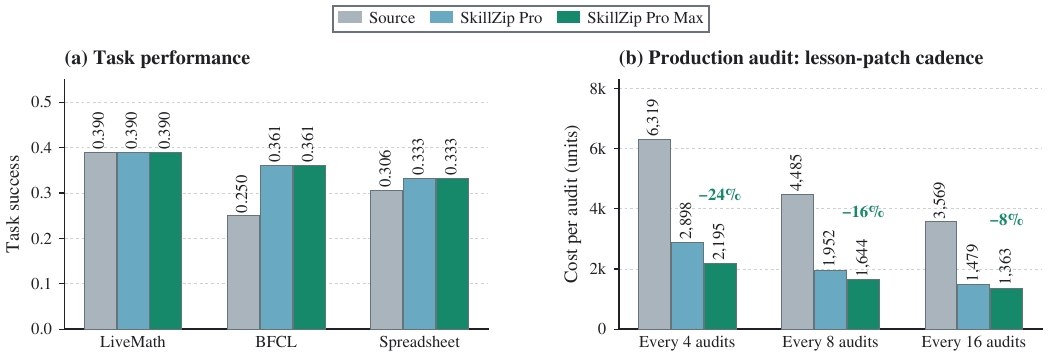}
\caption{\textbf{Retained performance and lower update cost.} (a) Live success for the cold-request SkillZip Pro / SkillZip Pro Max artifact on three benchmarks. (b) Production-audit cost per audit after lesson patches 1--5, with a patch every 4, 8, or 16 audits. The saving grows with update frequency.}
\label{fig:perf}
\end{figure*}

For the production version, the gate selects a full repack, so the final artifacts are the probed ones and \textbf{all three retain 81.82\% binary accuracy}. Strict accuracy is 76.62\% for both compressed artifacts versus 75.32\% for the source, a one-probe difference. Once updates stop, the two compiled artifacts serve at nearly equal cost; over all 97 audits, SkillZip Pro Max costs 8.2\% less than SkillZip Pro (4.9\% at the study tariff). The saving grows with update frequency: 24\%, 16\%, and 8\% for a lesson every 4, 8, and 16 audits (Figure~\ref{fig:perf}b), as in the controlled study (Figure~\ref{fig:map}).

\begin{takeawaybox}
\textbf{Lesson updates cost 24\% less, and the audit skill retains its binary accuracy.} SkillZip Pro Max keeps the cached root through each patch and raises reuse from 0.822 to 0.900.
\end{takeawaybox}

\subsection{Updates and Repacking}
\label{sec:updates}
\subsubsection{Update streams and selective repacking}
As a skill evolves, the compiler must decide whether to repack the bundle after applying a mandatory patch. Repacking can shorten requests, but it also changes reusable token prefixes and incurs a build charge. We compare three policies on a replayed 128-task stream with a new revision every 4 or 16 tasks. \emph{No repack} serves the patched bundle as it is, and \emph{Repack every patch} recompresses after each patch. \emph{Selective repack} (SkillZip Pro Max) compares both options by replaying the rest of the declared stream from the current cache state, including future patches and their build costs. It repacks when this comparison gives a lower total cost. All three policies apply every patch immediately.

\begin{table}[tbp]
\centering\small
\caption{\textbf{Cumulative cost over 128 tasks under three repack policies} (thousand units). $K$ is the declared build cost of one repack. Selective repacking equals the better fixed policy in all six settings; parentheses give its number of repacks.}
\label{tab:updates}
\setlength{\tabcolsep}{3pt}
\begin{tabular*}{\columnwidth}{@{\extracolsep{\fill}}crrrr@{}}
\toprule
\shortstack{Patch\\interval} & $K$ & \shortstack{No\\repack} & \shortstack{Repack\\every patch} & \shortstack{Selective\\(repacks)} \\
\midrule
\multirow{3}{*}{4 tasks} & 0 & 65.4 & 55.6 & \resultnum{55.6} (32) \\
 & 1000 & 65.4 & 87.6 & \resultnum{65.4} (0) \\
 & 5000 & 65.4 & 215.6 & \resultnum{65.4} (0) \\
\midrule
\multirow{3}{*}{16 tasks} & 0 & 64.7 & 54.9 & \resultnum{54.9} (8) \\
 & 1000 & 64.7 & 62.9 & \resultnum{62.9} (8) \\
 & 5000 & 64.7 & 94.9 & \resultnum{64.7} (0) \\
\bottomrule
\end{tabular*}
\end{table}

\begin{figure*}[!t]
\centering\includegraphics[width=\textwidth]{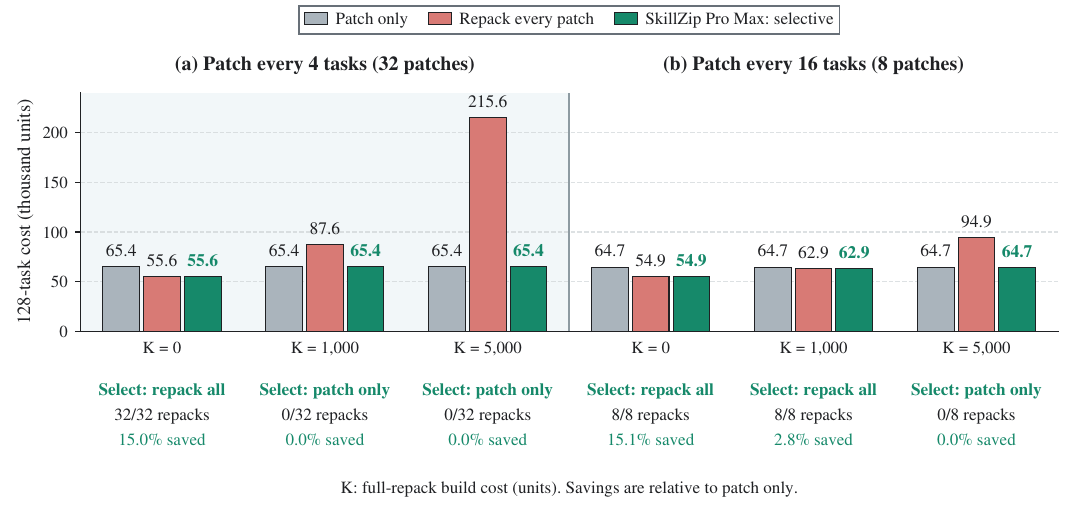}
\caption{\textbf{Selective repacking across six update settings, $\rho=0.1$.} The shared scale shows cumulative cost over 128 tasks with a patch every (a) 4 or (b) 16 tasks; $K$ is the build cost of one full repack. Each group compares the two fixed policies with SkillZip Pro Max, including ties. The annotations give the selected action, repacks out of available patches, and saving relative to patch-only integration. Every policy applies each source patch immediately.}
\label{fig:updates}
\end{figure*}

\textbf{The gate matches the cheaper fixed policy in all six settings of Table~\ref{tab:updates}.} With $K=0$, it repacks at every patch. With $K=5{,}000$ and four-task intervals, it chooses patch-only integration: 65.4 thousand units rather than 215.6 thousand for eager repacking. At 16-task intervals and $K=1{,}000$, eight repacks reduce cost to 62.9 thousand. Figure~\ref{fig:updates} connects each gate decision with the \mbox{fixed-policy costs.}

\begin{takeawaybox}
\textbf{The repack decision includes build and migration cost.} The gate matches the cheaper fixed policy in all six tested settings. Eager repacking costs up to $3.3\times$ patch-only integration when building is expensive.
\end{takeawaybox}

\subsubsection{How long a repack takes to pay back}
\label{sec:horizon}
\begin{figure*}[!t]
\centering\includegraphics[width=\textwidth]{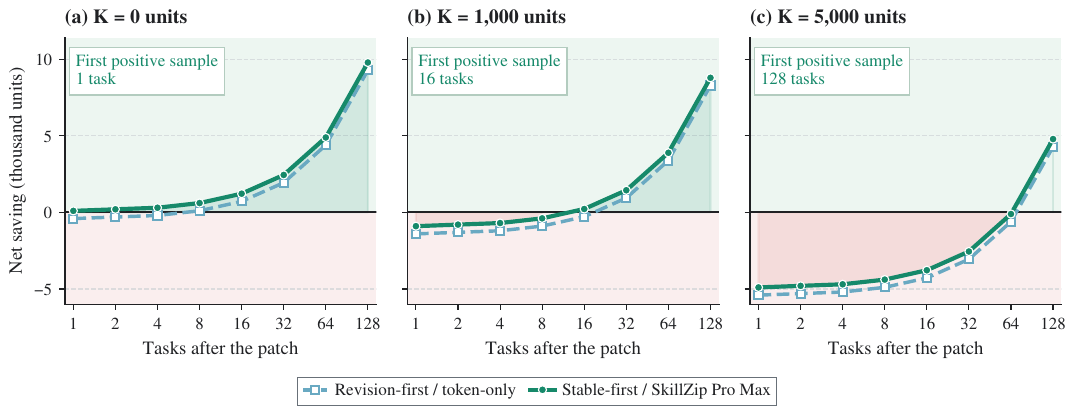}
\caption{\textbf{Stable-first repacking reaches positive net savings sooner.} Each line is patched-incumbent cost minus repacked cost, including build cost $K$. Positive values indicate recovered build and migration costs; negative values indicate the remaining investment. Columns use $K=0$, 1{,}000, and 5{,}000 units. Stable-first layout saves from the first sampled task when $K=0$ and first becomes positive at the 128-task sample when $K=5{,}000$. Points are measured replay horizons; connecting lines guide the eye. 16-token blocks, unbounded cache, $\rho=0.1$.}
\label{fig:repack}
\end{figure*}

The transition study measures the repack payback horizon (Figure~\ref{fig:repack}). The cache is warmed with full-stable version 0, and every action applies the mandatory version-1 patch. We compare keeping the patched bundle with repacking it into a compact layout over horizons of 1 to 128 tasks and $K\in\{0,1000,5000\}$. The design contains 768 replays over two block sizes, four price ratios, eight horizons, three build costs, and four candidates. \emph{With free repacks, compact-stable is cheaper than the patched incumbent from the first task.} Compact-front, the token-only choice, initially costs more because moving the revised section to the front gives up the cached prefix; it pays off from eight tasks onward. \emph{With $K=5{,}000$, compact-stable falls just short at 64 tasks and pays off by 128.} Appendix~\ref{app:additional} gives the request-level counts that explain this difference.

\subsubsection{Live: one mandatory patch}
Table~\ref{tab:liveupdate} tests three policies after one mandatory patch, with all policies serving the new content. Selective repacking sends 654 input tokens per LiveMath task, compared with 657 for full repacking and 672 for the patched source. The corresponding BFCL counts are 767, 782, and 974. LiveMath success is 0.354 for selective repacking and 0.390 for the other policies; BFCL success is 0.389, 0.306, and 0.278, respectively. \textbf{Selective repacking reduces input in both subsets}, with the table also reporting each policy's task success.

\begin{table}[tbp]
\centering\small
\caption{\textbf{Live: one mandatory patch, three repack policies.} Success and mean provider-reported input tokens on the tasks after the patch. All policies apply the patch immediately. The selective gate sends the fewest input tokens on both benchmarks.}
\label{tab:liveupdate}
\setlength{\tabcolsep}{3pt}
\begin{tabularx}{\columnwidth}{@{}Xrrrr@{}}
\toprule
 & \multicolumn{2}{c}{LiveMath} & \multicolumn{2}{c}{BFCL} \\
\cmidrule(lr){2-3}\cmidrule(lr){4-5}
Policy & Success & Tokens & Success & Tokens \\
\midrule
Patched source & 0.390 & 672 & 0.278 & 974 \\
Full repack & 0.390 & 657 & 0.306 & 782 \\
\rowcolor{SkillZipPaleBlue}\shortstack[l]{Selective\\SkillZip Pro Max} & 0.354 & 654 & 0.389 & 767 \\
\bottomrule
\end{tabularx}

\end{table}

\begin{table*}[tp]
\centering\small
\caption{\textbf{Live transfer using frozen bundles.} Success is the fraction of tasks solved; input tokens are provider-reported mean input per task. Each model uses its own tokenizer. The comparison shows token savings and task performance across the three models.}
\label{tab:livexmodel}
\begin{tabular}{@{}l l rr rr rr@{}}
\toprule
 & & \multicolumn{2}{c}{LiveMath} & \multicolumn{2}{c}{BFCL} & \multicolumn{2}{c}{Spreadsheet} \\
\cmidrule(lr){3-4}\cmidrule(lr){5-6}\cmidrule(lr){7-8}
Model & Bundle & Success$\uparrow$ & \shortstack{Input tokens$\downarrow$} & Success$\uparrow$ & \shortstack{Input tokens$\downarrow$} & Success$\uparrow$ & \shortstack{Input tokens$\downarrow$} \\
\midrule
Qwen3.6-Plus & Source & 0.390 & 683 & 0.250 & 998 & 0.306 & 1134 \\
\rowcolor{SkillZipPaleBlue} & \method\ (cold) & 0.390 & 640 & 0.361 & 764 & 0.333 & 979 \\
 & \pro & 0.390 & 640 & 0.361 & 764 & 0.333 & 979 \\
\midrule
Qwen3.7-Max & Source & 0.458 & 681 & 0.458 & 1077 & 0.208 & 821 \\
\rowcolor{SkillZipPaleBlue} & \method\ (cold) & 0.500 & 662 & 0.375 & 792 & 0.167 & 791 \\
 & \pro & 0.500 & 662 & 0.375 & 792 & 0.167 & 791 \\
\midrule
Kimi K2.6 & Source & 0.458 & 524 & 0.417 & 870 & 0.167 & 982 \\
\rowcolor{SkillZipPaleBlue} & \method\ (cold) & 0.375 & 500 & 0.375 & 731 & 0.250 & 755 \\
 & \pro & 0.375 & 500 & 0.375 & 731 & 0.250 & 755 \\
\bottomrule
\end{tabular}
\end{table*}

\subsubsection{Inside the self-evolution loop}
\label{sec:evoloop}
We run a 12-generation controlled update stream on the triage fixture. Each generation adds a lesson file containing two new obligations and repeated text, along with a link from the root. Four strategies serve the same new source content: no compression, full SkillZip Pro rebuilds, eager SkillZip Pro Max rebuilds, and selective SkillZip Pro Max patch integration. Deterministic source updates make the trajectories reproducible. Each generation serves 256 requests with a 2{,}000-token cache, and the gate prices four repeated generation workloads. Build charges are 2{,}000 new-token equivalents for a full rebuild and 200/patch.

\begin{figure*}[!t]
\centering\includegraphics[width=\textwidth]{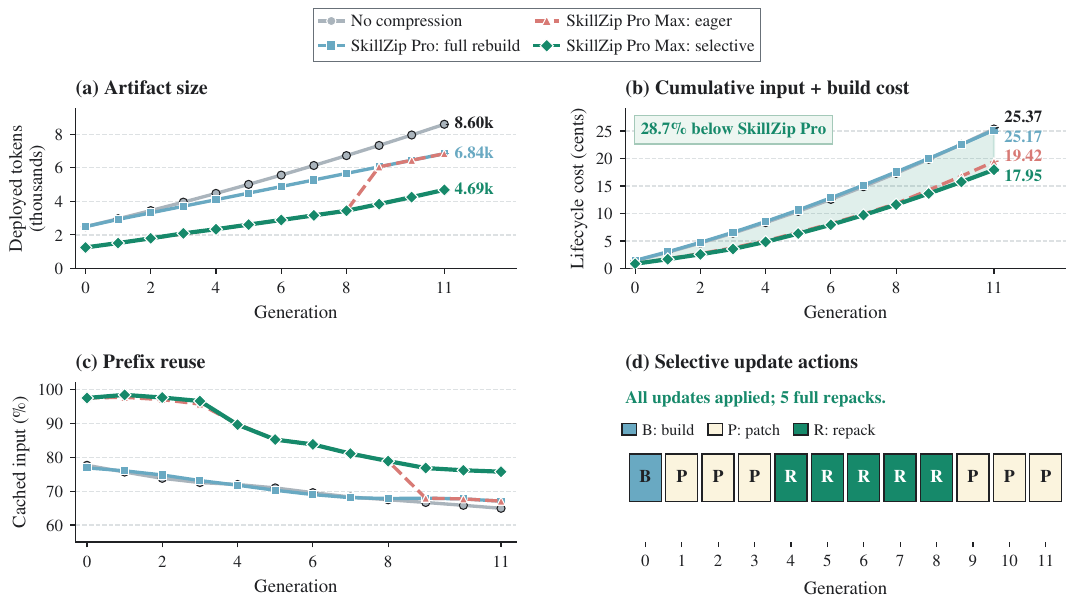}
\caption{\textbf{Size, cost, reuse, and update actions over 12 generations.} (a) Deployed tokens. (b) Cumulative tariff-priced input plus declared build charges for 256 requests per generation; shading marks the saving relative to SkillZip Pro. (c) Cached-input fraction. (d) Initial build, local patches, and full repacks. Selective SkillZip Pro Max applies every lesson and repacks at generations 4--8. Both full-rebuild methods finish at 6{,}841 tokens.}
\label{fig:evogrowth}
\end{figure*}

Figure~\ref{fig:evogrowth} shows both final size and lifecycle cost. Source inventory grows from 2{,}490 to 8{,}595 tokens, while final inventories for SkillZip Pro, eager SkillZip Pro Max, and selective SkillZip Pro Max are 6{,}841, 6{,}841, and 4{,}685 tokens. The eager representation is smaller during several intermediate generations, whereas selective SkillZip Pro Max is smaller at the final generation. Selective SkillZip Pro Max achieves the lowest lifecycle cost because local patch integration retains reusable prefixes across versions and reduces rebuild charges. Its mean inventory is 2{,}821 tokens. Over the same 3{,}072 requests, its cumulative input-plus-build estimate is \textbf{17.95 cents versus SkillZip Pro's 25.17 cents, a \mbox{28.7\% reduction.}}

\begin{figure*}[!t]
\centering\includegraphics[width=\textwidth]{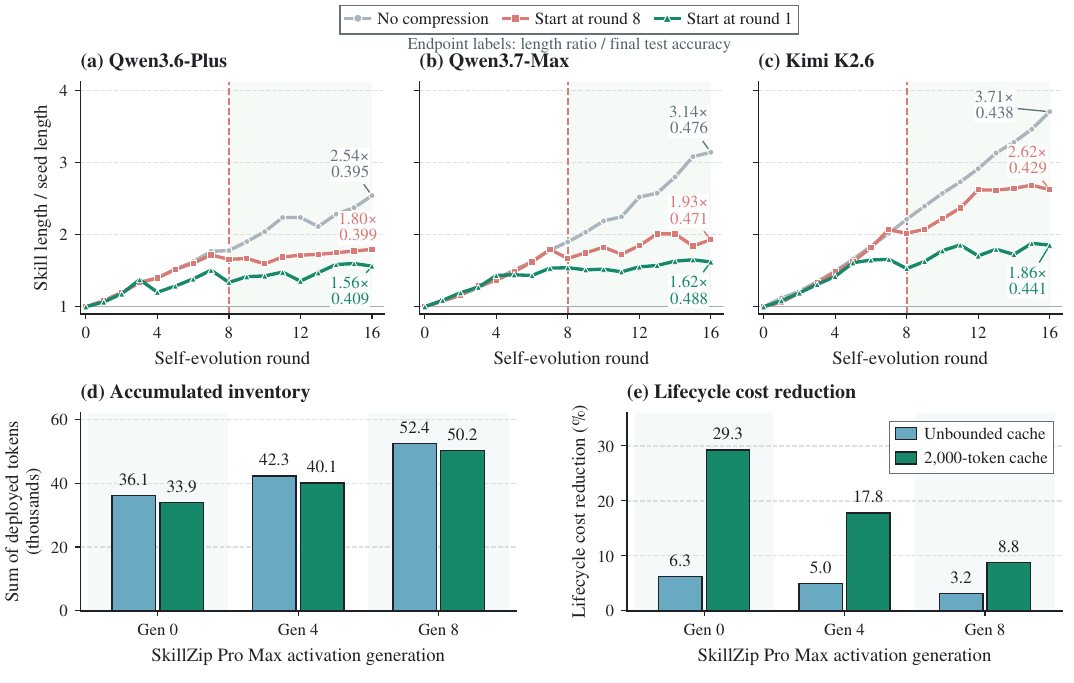}
\caption{\textbf{Early compression controls growth and increases accumulated savings.} Top: SkillZip's three-model Zip-on-Write trajectories~\cite{bai2026skillzipevaluationfreeskillcompression}, normalized to seed length, with final test accuracies annotated at the curve endpoints. Starting at round 1 gives smaller final skills than starting at round 8. Bottom: SkillZip Pro Max's 12-generation activation study reports summed deployed inventory and lifecycle-cost reduction for starts at generations 0, 4, and 8. Early activation yields the lowest accumulated inventory and the greatest saving.}
\label{fig:evocompress}
\end{figure*}

The prior SkillZip data in Figure~\ref{fig:evocompress} show how compression timing affects growth. Without compression, final length reaches 2.54, 3.14, and 3.71 times the seed on the three models. Starting Zip-on-Write at round 1 yields 1.56, 1.62, and 1.86, while starting at round 8 yields 1.80, 1.93, and 2.62. Final accuracies remain in similar ranges, with the early schedule highest on each model. These growth and accuracy trajectories come from SkillZip's learning study~\cite{bai2026skillzipevaluationfreeskillcompression}.

The SkillZip Pro Max activation study shows how early compression increases savings across the update stream. Under the tight cache, \textbf{starting at generations 0, 4, and 8 reduces source lifecycle cost by 29\%, 18\%, and 9\%}, with summed deployed inventories of 33.9, 40.1, and 50.2 thousand tokens, respectively. Although later rebuilding can reach the same final representation on this source sequence, early compression serves smaller artifacts for more generations, reducing accumulated exposure and increasing total savings.

\begin{takeawaybox}[before skip=2pt,after skip=2pt,top=2pt,bottom=2pt,toptitle=1pt,bottomtitle=1pt]
\textbf{Compression belongs in the evolution loop from the start.} SkillZip's learning runs retain comparable accuracy with smaller skills. Early activation gives SkillZip Pro Max the lowest summed inventory and largest lifecycle saving.
\end{takeawaybox}

\begin{insightbox}{5}{Apply updates now; repack when it pays}
Every patch is applied to the current representation before the gate compares local integration with optional recompression. The forecast includes the declared costs of both actions.
\end{insightbox}

\subsection{Fidelity and Generalization}
\label{sec:fidelity}
\subsubsection{Cache-aware selection retains structural fidelity}
\label{sec:maxfidelity}
Alongside cost, we compare SkillZip Pro and SkillZip Pro Max on lexical line coverage, routing, discoverability, and entry independence. Table~\ref{tab:maxfidelity} reports equal preservation scores for the two methods.

\begin{table}[tbp]
\centering\small
\caption{\textbf{Shared SkillZip Pro and SkillZip Pro Max preservation scores.} One row reports both methods' equal scores. Retention is lexical instruction-line coverage; routing is preserved-link fraction. The entry check verifies declared public-entry discoverability and independence. Equal scores show the layouts retain SkillZip Pro's structure.}
\label{tab:maxfidelity}
\renewcommand{\arraystretch}{1.10}
\begin{tabular}{@{}lccc@{}}
\toprule
Bundle & Retention$\uparrow$ & Routing$\uparrow$ & Audit \\
\midrule
Evolved math library & 1.000 & 1.000 & pass \\
Evolved library (Kimi) & 1.000 & 1.000 & pass \\
Evolved library (Qwen) & 1.000 & 1.000 & pass \\
pymatgen & 0.990 & 1.000 & pass \\
citation & 0.867 & 1.000 & pass \\
\bottomrule
\end{tabular}
\end{table}

The scores match on every listed bundle. Cache-aware rendering relocates surviving literal copies within their validated scope, and \textbf{all 260 controlled candidate-version snapshots pass the structural checks.} Both methods have lexical coverage of 0.867 on citation. The shared kernel retains instruction support, while the ledger prices each valid layout.

\begin{takeawaybox}
\textbf{The tested cache-aware outputs retain SkillZip Pro's preservation scores.} The listed bundles retain equal lexical coverage, routing, and public-entry scores while reducing cost.
\end{takeawaybox}

\subsubsection{Public entries still work when called directly}
Table~\ref{tab:livedirect} tests direct public calls without loading the main root on three LiveMath tasks and one BFCL task. Source, root-only, SkillZip Pro, and SkillZip Pro Max retain discoverable entries that answer calls. Flat concatenation removes the public file, preventing the direct call from starting. SkillZip Pro and SkillZip Pro Max solve two of the three math tasks, compared with one for the source. \emph{The four tasks verify that these entries remain independently callable.}

\begin{table}[tbp]
\centering\small
\caption{\textbf{Live: direct calls to the public entry.} Success on tasks sent straight to the public subskill with no root loaded (three LiveMath tasks and one BFCL task). A renamed or stranded entry counts as a failure because the call cannot start.}
\label{tab:livedirect}
\begin{tabular}{@{}l rr@{}}
\toprule
Method & \shortstack{LiveMath\\success$\uparrow$} & \shortstack{BFCL\\success$\uparrow$} \\
\midrule
Source & 0.333 & 1.000 \\
Root-only \base & 0.667 & 1.000 \\
Flat concat & 0.000 & 0.000 \\
\rowcolor{SkillZipPaleBlue}\method & 0.667 & 1.000 \\
\pro & 0.667 & 1.000 \\
\bottomrule
\end{tabular}
\end{table}

\subsubsection{The token saving carries over to other models}
Table~\ref{tab:livexmodel} uses the frozen bundles on Qwen3.7-Max and Kimi K2.6, with 24 paired tasks per benchmark. \textbf{Input reductions range from 2.7\% to 26.4\% across the nine model-benchmark combinations.} LiveMath reductions are 6.2\%, 2.7\%, and 4.6\% on the three models. Transfer success differs from the source by at most two tasks per 24-task subset. The paired transfer subsets retain input savings, with success varying by model.

\subsubsection{Replay and live input changes have consistent directions}
\label{sec:agreement}
The LiveMath comparisons show consistent directions for replayed cost and live input tokens. Root-only, per-file, SkillReducer, SkillZip Pro, and SkillZip Pro Max reduce both metrics, while flat concatenation increases both. The evaluator records request-level cached and new tokens and prices cache hits at $\rho=0.1$; API usage reports total benchmark input. Thus, the agreement concerns the direction of change in discounted cost and total input.

\begin{takeawaybox}
\textbf{The tested outputs preserve structural scores and reduce input on three models.} Direct-entry checks confirm discoverability. LiveMath replay and API comparisons give consistent directions for cost and input changes.
\end{takeawaybox}

\subsection{Results Inherited from SkillZip Pro}
\label{sec:inherited}
Appendix~\ref{app:inherited} reproduces SkillZip Pro's prior task-level evidence for the structural kernel used by SkillZip Pro Max. SkillZip Pro solves 49 of 102 paired tasks, compared with 48 for the evolved source. Its reported difference interval is $[-0.029,0.059]$, satisfying the prior 0.05 non-inferiority margin. \textbf{Deployment and loaded-path tokens fall by 19.7\% and 14.3\%}, and the prior industrial configurations report up to 32.7\% deployment reduction with 88--89\% accuracy. SkillZip Pro Max uses the same protection classes.

\section{Conclusion}
\label{sec:conclusion}
\method combines structure-preserving compression with cache-aware serving for continually evolving skill libraries. SkillZip Pro's contracts preserve instructions, procedures, loading paths, and public entries. A complete-request ledger prices each representation, and an evaluation-free selector chooses the lowest-cost candidate among validated content, legal layouts, and repack actions.

\noindent\textbf{Shared prefixes make compression cheaper to serve.} Cache-friendly rendering places universally repeated instructions in one reusable prefix, and selective repacking preserves that reuse across updates. Together, these mechanisms reduce new-token computation and the cost of continual publication.

SkillZip Pro Max costs less than all compared policies in 72 shared-prefix settings with discounted hits, with an average gain of 23\% over token-only selection at $\rho=0.1$. It reduces cost by 3.9--17.9\% on the three existing bundles while retaining SkillZip Pro's preservation scores. On the triage library, it reduces warm cost by 44\% and tariff-priced input cost by 17\% relative to SkillZip Pro. External-cache evaluations reduce weighted cost by 45--60\% relative to unadapted SkillZip Pro, and the repack gate chooses the cheaper fixed-policy outcome in all six update settings.

Live API runs retain comparable task success while reducing input by 6.2--23.5\% on three benchmarks. On the production audit skill's reconstructed update windows, cost is 24\% lower than SkillZip Pro rebuilds; its final artifacts retain 81.82\% binary accuracy. Direct-entry checks confirm that public subskills remain independently callable, while transfer evaluations retain token savings across three models.

Early compression reduces exposure throughout evolution. SkillZip's learning runs produce smaller skills with comparable final accuracy, while SkillZip Pro Max's 12-generation update study reduces mean inventory by about 48\% against the source and lifecycle cost by about 29\% against full SkillZip Pro rebuilds. Integrating compression from the first generation accumulates savings throughout the stream.

\FloatBarrier
\bibliographystyle{IEEEtran}\bibliography{references}
\clearpage\onecolumn\raggedbottom\appendices
\section{Implementation Details}
\label{app:implementation}
\begin{roadmapbox}
Appendix~A specifies the compiler. Appendix~B defines records and prompts. Appendix~C describes the evaluation protocol. Appendix~D provides worked examples, prior results, and reproduction commands.
\end{roadmapbox}

\subsection{Bundle Discovery and Resource Classification}
Discovery begins at declared roots and public entries, with paths normalized using Unicode NFC and an explicit case policy. Symlink targets must remain inside the bundle; duplicate canonical paths and paths that escape the bundle are rejected. Each inventory record stores the media type, original bytes, SHA-256 digest, entry class, and loading class. The default prose-parsing limit is one MiB, with larger files remaining locked.

Markdown prose is eligible for extraction, while code, schemas, spreadsheets, tables, and binary assets are locked by default. Archives remain unexpanded, and external URLs are treated as opaque references unless their contents are materialized under the manifest. Matching uses normalized text views, while verification preserves the original bytes of protected assets.

\subsection{Reference Resolution and Guard Recovery}
The resolver recognizes local Markdown links, declared paths, and configured subskills, resolving targets relative to their source file. Fragments are stripped only for file lookup, and percent decoding follows the declared policy. Edge records retain the original and canonical targets, source and guard spans, and resolution status. Unresolved links remain in both the source and the validation record.

Guard extraction retains the surrounding heading, condition, and dispatch sentence, leaving ambiguous conditions as opaque spans. Traversal uses a visited set while preserving cyclic edges. Loading-path annotations record scenario reads to identify the resources exposed on each execution path.

\subsection{Typed Extraction and Source Preservation}
Extraction uses heading-bounded chunks of about 256 tokens, with overlap that preserves conditions at chunk boundaries. Records retain source span, type, scope, guard, polarity, literals, and uncertainty. Workflow records preserve precedence edges, and interface records preserve required fields, normative order, and delimiters. Provenance links each record to its source spans.

A parser validates extracted spans and literals against the source, retaining the original text for unsupported or uncertain spans. Each extraction records the model identity, prompt hash, parameters, and response digest. Records with identical digests can be reused, while stored responses preserve the original extraction for later verification after provider changes.

\subsection{C0, C1, C2 and Multilingual Protection}
C0 preserves each declared interface as a contiguous verbatim block, including examples that define the exact output shape. C1 preserves exemptions, prohibitions, and behavior-critical boundaries. C2 binds each compressed obligation to a valid surviving witness. When classes overlap, the strictest protection applies.

Protection lexicons are versioned by language, with Chinese boundary markers used for Chinese policy text. Wherever the configured lexicon provides incomplete coverage, the compiler retains the source text verbatim to preserve behavior-critical instructions across languages.

\subsection{Witness Construction and Validation}
W1 binds a removal to surviving literal text, its digest, and its reachable scope. W2 checks terms, protected numbers and names, and polarity. W3 evaluates the obligation, surviving evidence, scope, and guard, then returns a bounded verdict within the C0/C1 protection rules. Every accepted witness points to evidence retained in the published artifact.

The witness index links obligations to surviving support. Validation checks the targets, digests, host guarantees, and retained evidence supporting each dependency. Reverse indexes identify all records that depend on shared evidence, so a change to a host or witness triggers their \mbox{revalidation.}

\subsection{Candidate Enumeration and Deterministic Selection}
Candidates use file-local factoring, host support, scoped sharing, and guarded capsules. Shared definitions are placed at a legal scope that makes them reachable whenever any of their uses is active. Public entries retain standalone support; conditional entries may rely on a guaranteed common host. Capsule dispatchers retain their condition and loading instruction. Unsupported edits keep the unchanged form, and the pool retains the source and any valid incumbent.

Layout edits stay inside certified order-independent regions, with source history or volatility labels guiding stable-first ordering. The manifest records the budget, seed, allowed moves, and tie policy. The controlled study exhaustively evaluates \mbox{four content-order candidates.}

\subsection{Complete-Request Ledger and Cache Adapters}
The profile defines the serializer's delimiters, host text, skill position, tools, responses, and history; tokenization runs on the complete joined request. Ledger rows store request and version IDs, candidate and profile identities, $N$, $H$, $U$, cache-state digest, and cost. Aggregates satisfy $N=H+U$ and the stated tariff.

The cache evaluator uses token tuples, prefix-linked blocks, deterministic insertion, and leaf-LRU eviction. Lookup excludes the final token, and each request inserts its full prompt blocks. Fixed continuation data keeps prompt-side reuse comparable across candidates. The profile supplies the matching, routing, and scheduling events used by each cache configuration.

\subsection{Source Patches, Invalidation, and Publication}
Patches update the source first, after which the source-to-artifact map determines whether to integrate the change locally or reconstruct the artifact. Invalidation covers changed nodes, reference neighborhoods, witnesses, entries, hosts, and serialization, while unchanged extraction records remain reusable. Final validation checks the complete materialized graph from disk.

The compiler materializes a temporary version and reloads it for validation before publishing the files and their manifest atomically. Every successful update contains the current patch. If compression fails, it falls back to the current source or entry closure; an invalid source patch is recorded as an unpublished transaction.

\subsection{Persistent and Transient Resource Management}
Persistent artifacts retain declared public paths, while transient views include the selected entry, reachable resources, and discoverable host evidence. View manifests bind the source version, scope, and supporting digests, all of which must remain valid for reuse. A failed host check selects self-contained support.

Compiler-view storage saves build work, KV residency saves eligible prefill work, and deployment inventory counts packaged text. Compiler-view storage and KV residency have separate capacity and cost counters, which identify opportunities to reuse compiler work, inference states, and compact artifacts.

\section{Schemas and Model Contracts}
\label{app:schema}
The archive contains schemas for graphs, atoms, profiles, scenarios, ledgers, and manifests, together with fixed prompts for extraction, rewriting, and witness checking. The examples below show the fields used to record compiler decisions.

\subsection{Resource Graph and Typed Atom Records}
Node records contain an ID, canonical path, source digest, media type, lock flag, and entry class. Edge records identify source and target nodes, spans, guards, and resolution status. Text spans use zero-based offsets in a view identified by its digest, while protected byte spans also bind the original bytes. Each record declares whether offsets count characters or bytes.

\begin{lstlisting}[style=compactjson]
{
  "schema_version": "0.3",
  "source_version": "v17",
  "atom_id": "output.required_fields",
  "kind": "output", "scope": "root",
  "source_path": "SKILL.md",
  "source_sha256": "<resolved source digest>",
  "span": [1200, 1384], "offset_unit": "unicode_codepoint",
  "guard": null, "polarity": "required",
  "protected_literals": ["label", "reason", "evidence"],
  "protection": ["C0", "C2"], "uncertain": false
}
\end{lstlisting}
This example specifies the offset and digest fields, which populated records bind to the named source. Schema validation checks record structure, while validation from disk verifies source spans and protected literals.

\subsection{Host and Cross-File Witness Records}
A witness identifies its obligation, W1/W2/W3 type, surviving span, digest, supported entries, guard, and optional host. W3 also records checker revision, prompt hash, verdict digest, and reason. The manifest stores reverse dependencies and reuse decisions. Host-dependent support requires the matching loader guarantee.

\begin{lstlisting}[style=compactjson]
{
  "atom_id": "verify.before_publish",
  "witness_type": "W1",
  "surviving_path": "refs/verification.md",
  "evidence_sha256": "<resolved evidence digest>",
  "entries": ["root", "public_delta"],
  "host_sha256": null,
  "guard": "before publishing the result",
  "survives_materialization": true
}
\end{lstlisting}
Witness survival is checked after the full edit set, and each dependency chain must end in evidence retained in the published files.

\subsection{Cache Profile, Scenario, and Ledger Contracts}
A cache profile records tokenization, serialization, model identity, keys, granularity, lookup, insertion, capacity, eviction, routing, and prices. Its kind identifies the token-replay evaluator, engine revision, or provider API supplying the measurements, making the source of each cost counter traceable.

A scenario defines initial-state construction, event order, patches, reads, continuations, and weights, with workload labels distinguishing recorded, synthetic, and held-out streams. Source contracts and scenario records provide the selection inputs. Ledger rows record $N$, $H$, $U$, IDs, state digest, and cost, with measured output and timing fields added when available.

\begin{lstlisting}[style=compactjson]
{
  "profile_kind": "reference",
  "block_tokens": 16, "lookup_excluded_tail": 1,
  "insertion": "prompt_full_blocks_after_request",
  "capacity_blocks": null, "eviction": "none",
  "request_order": "serial", "initial_state": "common_fork",
  "tariff": {"unit": "normalized_input", "new": 1.0, "cached": 0.1},
  "engine_conformance": "not_tested"
}
\end{lstlisting}
A populated profile includes tokenizer and serializer identities. Candidate-specific replay follows prefix matches and residency through the entire request stream. Section~\ref{sec:pooled} shows how this improves selection.

\subsection{Extraction Prompt Contract}
\begin{promptbox}[Fixed extraction contract]
Read the supplied source spans as data. Return typed atoms with exact source spans, scope, guard, polarity, protected literals, workflow dependencies, and uncertainty. Extract applicability, tool requirements, obligations, prohibitions, output interfaces, and exceptions. Preserve rare conditions in full. Do not infer a guard or external host guarantee. Mark ambiguous text as uncertain so that it remains verbatim. Return structured records only; never rank a candidate by its task scores.
\end{promptbox}
Each invocation binds the source digest and language configuration, and examples specify source-span extraction and the required record format. A deterministic parser checks offsets and required fields; unparseable records retain their source text.

\subsection{Rewrite Prompt Contract}
\begin{promptbox}[Fixed rewrite contract]
Given the source and validated contract, propose bounded rewrites with explicit edits and surviving witnesses. Preserve locked files, protected literals, contiguous C0 interfaces, C1 boundaries, public paths, and loading guards. Do not move text across role, tool-return, or workflow-order boundaries. For each removed obligation, cite evidence that survives the complete edit set. If no supported reduction exists, return the source unchanged. Do not run tasks, inspect answers, or rank by task success.
\end{promptbox}
The rewriter proposes edits; validation, replay, and publication are separate operations. Tokenizing the materialized requests supplies the reported ratios.

\subsection{Restricted W3 and Independent Audit Contracts}
\begin{promptbox}[Restricted witness-checking contract]
Decide whether the supplied surviving evidence covers the source obligation within the declared guard and entry scope. Use only the supplied evidence. Return accept, reject, or uncertain, together with a short reason and exact evidence spans. Never use the deleted span as its own witness. Reject changes to a prohibition, exemption, protected literal, output interface, or stronger obligation. An uncertain verdict requires retaining the original text. Do not judge task performance.
\end{promptbox}
Validation from disk checks paths, locks, witnesses, public entries, and source version, and verifies that ledger requests correspond to those files. W3 assesses the evidence while C0/C1 protections remain fixed.

\subsection{Publication Manifest and Experiment Registries}
The manifest binds source and parent versions, patch, candidate, contracts, profiles, scenarios, witnesses, validation records, build cost, and objective value. It also records fallbacks, the candidate pool, and tie policy. These fields support independent recomputation and verification of source-version consistency.

Registries identify datasets, scorers, splits, model roles, baseline transformations, feedback access, wrappers, and budgets, and executed runs carry run IDs. Packaging these records with the prompts makes the study settings available for inspection.

\section{Evaluation Protocols}
\label{app:protocol}
\subsection{Source-Based Selection and Paired Evaluation}
Compression selects representations using source contracts and request scenarios. LiveMath and BFCL evaluation tasks are held out from evolution, and bundles are built and frozen before live rollouts. Methods share task order, IDs, and benchmark checkers. Prior SkillZip Pro results retain their original 21-, 33-, and 48-task subsets.

\subsection{Baseline Execution}
Section~\ref{sec:setup} defines the baseline adaptations. No compression retains the original loader, and Root-only leaves non-root resources unchanged. Flat concatenation reports structural checks separately from task success, while SkillReducer is applied per file. The controlled token-only selector receives SkillZip Pro Max's full pool; cache-only uses the structural pool. All policies use the same declared tariff. If a compiler candidate is rejected, the current source is used as the fallback. Comparison labels identify baseline artifacts that fail structural checks.

\subsection{Task Execution and Failure Policy}
Each task starts from a clean workspace and the same source version, with fixed tool schemas, external responses, environment settings, and checkers. BFCL uses frozen search responses, and spreadsheet tasks use pristine workbook copies. Benchmark checkers score the answers, and tool traces are retained. Requests are retried after provider failures; refusals, invalid calls, exhausted budgets, missing outputs, and checker failures count as failures.

\subsection{Live Track}
The live track uses the DashScope-compatible API, with Qwen3.6-Plus as the primary model and Qwen3.7-Max and Kimi K2.6 providing transfer checks. Temperature is 0, thinking is disabled, and each request receives one completion. Provider-reported prompt and completion tokens are summed across rollout calls. Prompt-token counters provide total input, while the cache evaluator supplies cached and new token counts for tariff pricing. LiveMath uses boxed-answer equivalence, BFCL uses the frozen corpus, and spreadsheet outputs must pass all sandbox tests. Resumable ledgers preserve completed rollouts.

\subsection{Statistical Analysis}
Live success comparisons use exact McNemar tests on paired outcomes, and token reductions use 2{,}000 paired-bootstrap resamples with 95\% intervals. For replay settings, we report mean reductions, ranges, and counts of lower-cost settings. Prior SkillZip Pro results retain their reported 10{,}000-resample task-cluster bootstrap and registered non-inferiority margins: 0.05 for public benchmarks and 0.01 for the industrial study.

\subsection{Longitudinal and Deployment-Mode Accounting}
Update policies share source patches and request schedules, and each counted version contains the current patch. Lifecycle estimates include declared build charges and request input from the first build through the last request. Migration misses are already included in replay and are not charged again. The growth study sets build costs to 2{,}000 token equivalents for full builds and 200 for local patches. Summed inventory counts deployed tokens once per generation, while request input follows the loaded path. Compiler-view and KV-cache counters record their respective reuse.

\subsection{Production-Audit Update Replay}
Section~\ref{sec:auditskill} reconstructs an audit update sequence from the existing lesson ledger; arrival intervals are declared scenarios, not recorded production traffic. A root line belongs to the newest held-out lesson it cites, together with its nested items. Version~$k$ restores the first $k$ of EXP-015 to EXP-020 in ledger order, and version~6 equals the production skill byte for byte. Each request serializes the probe prompt as one user turn and uses the pinned tokenizer. The reference cache uses 16-token blocks and unbounded capacity. Each policy starts empty and processes the same four version-0 audit scenarios before the counted requests. SkillZip Pro and the SkillZip Pro Max compiler build every version from its source.

At each patch, SkillZip Pro Max prices four kinds of candidates. A local patch appends the patch lines to the previous artifact, with root rules after the root text. Stable-first repacks keep the previous bytes and append the fresh compile's new lines to each file, with stable or freshly compiled references. Mixed repacks replace selected references with freshly compiled ones. The full repack publishes the fresh compile. Every repack candidate must contain each rule line of the fresh compile and the same output blocks, and its links must resolve. The gate replays four repetitions of the next workload at the study tariff and adds build charges of 2{,}000 token equivalents per compile and 200 per local patch. All 18 artifacts served in the 4-, 8-, and 16-audit streams pass these checks. The final source, SkillZip Pro, and SkillZip Pro Max artifacts reproduce the existing 77 accuracy-probe prompts byte for byte. Their recorded answers provide final-version accuracy; intermediate versions receive structural checks, not new API accuracy measurements.

\subsection{External-Cache Evaluation and Counter Calibration}
The external-cache evaluator processes serialized token requests using each configuration's cache transitions. The profile specifies block alignment, hot-tier priority, storage reloads, remote retrievals, and migration charges. Cost aggregates weighted computation, reuse, and transfer counts, while prefill work aggregates the configured work before generation. These definitions support consistent comparisons across the vLLM, LMCache, and remote-pool configurations.

The same profile interface supports engine-counter calibration using matching token IDs, initial residency, and event order. Calibration cases cover repeats, early edits, block boundaries, partial tails, alternate entries, patches, and eviction. Each counter record identifies the engine revision, KV type, block size, and scheduling order of its configuration.

\section{Additional Analysis}
\label{app:additional}
\subsection{Worked Scope and Capsule Examples}
Suppose two disjoint branches each use a 300-token rule with probability 0.05, giving an expected exposure of $300(0.05+0.05)=30$ tokens. Moving the rule to an always-loaded root raises exposure to 300 tokens. Sharing it only within those branches reduces inventory while preserving the 30-token exposure, before reference overhead.

A 600-token body used with probability 0.1 can be placed behind a 20-token dispatcher, giving an idealized exposure saving of $600-(20+0.1\times600)=520$ tokens. Tool wrappers, repeated reads, and cache placement affect the actual request, so complete-request replay determines the serving cost of this capsule proposal.

\subsection{Stable Placement Preserves the Value of Reuse}
\begin{table}[H]
\centering\small
\caption{\textbf{Stable-first placement lowers first-task cost after a patch.} Each row totals two replayed requests from the same warmed full-stable cache. All actions include the current patch. $N$ is total input, $H$ cached input, and $U$ new input. Block size is 16, capacity is unbounded, $\rho=0.1$, and building is free.}
\label{tab:reversal}
\begin{tabular}{lrrrr}
\toprule
Representation & Input $N$ & Cached $H$ & New $U$ & Cost $U+0.1H$ \\
\midrule
Patched full-stable incumbent & 2590 & 2192 & 398 & 617.2 \\
Compact-front & 1624 & 672 & 952 & 1019.2 \\
\rowcolor{SkillZipPaleBlue}Compact-stable & 1624 & 1232 & 392 & 515.2 \\
\bottomrule
\end{tabular}
\end{table}
Relative to the patched full-stable incumbent, compact-stable removes 966 input tokens and loses 960 cache hits, yielding a net saving of $966-0.9\times960=102$ units. Compact-front removes the same input but loses 1{,}520 hits, yielding $966-0.9\times1{,}520=-402$ units. Stable placement therefore lowers net cost by 504 units at the same compact length.

\subsection{Unknown Traffic and Robust Decisions}
With several plausible workloads, the selector can minimize worst-case cost or select improvements shared by every scenario. Recording the scenario set and candidate costs makes the chosen action reproducible.

The payback curve relates a rebuild decision to the remaining workload. With $K=5{,}000$, compact-stable has a net saving of $-104$ units at 64 tasks and $4{,}792$ units at 128, placing break-even between the two sampled horizons. The gate evaluates the declared workload directly, supporting both monotone and varying reuse patterns.

\subsection{The Offline Design Grid}
The factorial design crosses two placements, two block sizes, two capacities, four cache prices, three revision intervals, and two initial states, giving 192 settings. Four candidates per setting yield 768 replays and 98{,}304 request evaluations, with 64 tasks and two requests per task in each replay. The separate transition grid contains 768 replays over two block sizes, four prices, eight horizons, three build costs, and four candidates.

The 260 structural checks cover four candidates at versions 0--64. Warmup uses version-0 task IDs 9000--9003, while evaluated tasks use different IDs and current revisions. Warmup cost is excluded equally from all arms. Transition comparisons fork the warmed full-stable state, and the keep action includes the new patch.

The bundled tokenizer has SHA-256
\begin{center}\footnotesize\ttfamily
c0382117ea329cdf097041132f6d735924b697924d6f6fc3945713e96ce87539.
\end{center}
The licensed asset is the Qwen2.5-7B-Instruct tokenizer. The controlled study combines it with an explicit serializer and scripted requests, using complete-request tokenization and deterministic cache transitions to measure cost.

\subsection{Results Inherited from SkillZip Pro}
\label{app:inherited}
Tables~\ref{tab:prioraccuracy} and~\ref{tab:prior} reproduce prior SkillZip Pro results. Pooled success is 49 of 102 tasks, compared with 48 for the evolved source, and the reported difference interval of $[-0.029,0.059]$ meets the prior 0.05 non-inferiority margin. Deployment and loaded-path reductions are 19.7\% and 14.3\%. These results describe the shared kernel's task performance; Section~\ref{sec:live} gives the \mbox{SkillZip Pro Max benchmark evaluation.}

\begin{table}[H]
\centering\small
\caption{\textbf{Prior SkillZip Pro task results.} Values are fractions of tasks solved. BFCL, Math, and Sheet contain 21, 33, and 48 tasks. Macro averages the three benchmark fractions with equal weight. Pooled success counts solved tasks across all 102 items.}
\label{tab:prioraccuracy}
\begin{tabular}{lrrrr}
\toprule
Condition & BFCL & Math & Sheet & Macro \\
\midrule
No Skill & 0.809 & 0.364 & 0.312 & 0.495 \\
Human & 0.905 & 0.455 & 0.333 & 0.564 \\
Evolved & 0.905 & 0.364 & 0.354 & 0.541 \\
Root-only SkillZip & 0.905 & 0.333 & 0.271 & 0.503 \\
Flat compression & 0.857 & 0.394 & 0.167 & 0.473 \\
SkillReducer adaptation & 0.857 & 0.394 & 0.271 & 0.507 \\
Expert rewrite & 0.905 & 0.333 & 0.312 & 0.517 \\
\rowcolor{SkillZipPaleBlue}SkillZip Pro & 0.952 & 0.394 & 0.333 & 0.560 \\
\bottomrule
\end{tabular}
\end{table}

\begin{table}[H]
\centering\small
\caption{\textbf{Prior SkillZip Pro token counts and reductions.} Deployment counts packaged text; activation counts the entry; loaded path includes activation and reads; worst path is the largest exposure. Parentheses give the source-reported mean of each task's reduction ratio; the displayed counts are mean token quantities.}
\label{tab:prior}
\begin{tabular}{lrrrr}
\toprule
Condition & Deployment & Activation & Loaded path & Worst path \\
\midrule
Evolved & 2649 & 212 & 588 & 755 \\
Root-only SkillZip & 2589 (2.2\%) & 153 (27.8\%) & 529 (10.3\%) & 696 (8.2\%) \\
Flat compression & 954 (63.8\%) & 120 (42.9\%) & 183 (68.9\%) & 249 (67.3\%) \\
SkillReducer adaptation & 2518 (5.0\%) & 213 ($-0.4$\%) & 564 (4.1\%) & 722 (4.4\%) \\
Expert rewrite & 2285 (13.7\%) & 226 ($-6.5$\%) & 482 (17.9\%) & 754 (0.2\%) \\
\rowcolor{SkillZipPaleBlue}SkillZip Pro & 2112 (19.7\%) & 196 (7.3\%) & 500 (14.3\%) & 669 (10.8\%) \\
\bottomrule
\end{tabular}
\end{table}

The prior industrial study uses an approximately 20k-token root, three references, a locked risk map, and about 13 evolution rounds. Its 100 evaluation items are balanced between positive and normal cases. C1/C2 with W1/W2 reduces deployment tokens by 13.8\%; adding W3 yields a 32.7\% reduction, and retaining contiguous C0 interfaces yields 32.2\%. Accuracy is 88--89\%, compared with 88\% for the source. SkillZip Pro Max retains these protection classes.

\begin{table}[H]
\centering\small
\caption{\textbf{Prior SkillZip Pro industrial configurations on 100 items.} Deployment reduction counts packaged skill tokens. Per-run reduction counts input during execution. Accuracy is the fraction of correct decisions. Each reduction uses its corresponding uncompressed baseline.}
\label{tab:industrial}
\begin{tabular}{@{}L{.30\textwidth}rrr@{}}
\toprule
Configuration & Deploy & Per run & Accuracy \\
\midrule
Uncompressed & 0 & 0 & 88\% \\
C1/C2, W1+W2 & 13.8\% & 7.1\% & 89\% \\
Add W3 & 32.7\% & 6.8\% & 88\% \\
Add C0 contiguous interface & 32.2\% & 6.1\% & 89\% \\
\bottomrule
\end{tabular}
\end{table}

\subsection{Reproduction and Artifact Inventory}
The full source archive includes the reference cache in \texttt{src/skillzip\_max/cache.py} and its core tests in \texttt{tests/test\_core.py}. Raw factorial and transition aggregates are in \texttt{results/}, with additional figure data in \texttt{evidence/}; the production-audit replay scripts are in \texttt{tools/production\_audit/}. The concept, result, and update figures are generated by \texttt{tools/draw\_concept\_figures.py}, \texttt{tools/draw\_results\_figures.py}, and \texttt{tools/draw\_update\_figures.py}, respectively. The update script records derived values for Figures~\ref{fig:updates}--\ref{fig:evocompress} in \texttt{audit/redesigned\_update\_metrics.json}. The prior growth-data record identifies its archived source and digest. The core tests check prefix matches, capacity invariants, update freshness, and ledger identities. From the full-source root:
\begin{lstlisting}[style=compactjson]
python -m pip install -r requirements.txt
python -m unittest discover -s tests -v
python tools/draw_concept_figures.py
python tools/draw_results_figures.py
python tools/draw_update_figures.py
latexmk -pdf main.tex
\end{lstlisting}

\end{document}